\documentclass[11pt,letterpaper]{article}
\usepackage[margin=1in]{geometry}
\usepackage[T1]{fontenc}
\usepackage{times}
\DeclareTextCompositeCommand{\v}{T1}{c}{{\fontfamily{lmr}\selectfont\char163\relax}}
\usepackage{graphicx,booktabs,array}
\usepackage{amsmath,amssymb,amsthm}
\usepackage[numbers,sort]{natbib}
\usepackage[colorlinks=true,allcolors=blue]{hyperref}
\newcommand{\doi}[1]{doi: \begingroup\urlstyle{rm}\href{https://doi.org/#1}{\nolinkurl{#1}}\endgroup}
\hypersetup{
  pdftitle={Strict Stability Limits Reliable Counting with Test-Time Gradient Updates}
}

\theoremstyle{plain}
\newtheorem{theorem}{Theorem}
\newtheorem{lemma}[theorem]{Lemma}
\newtheorem{proposition}[theorem]{Proposition}
\newtheorem{corollary}[theorem]{Corollary}
\theoremstyle{definition}
\newtheorem{definition}{Definition}
\newtheorem{assumption}{Assumption}
\newtheorem{example}{Example}
\theoremstyle{remark}
\newtheorem{remark}{Remark}

\DeclareMathOperator{\diam}{diam}

\newcommand{\RR}{\mathbb{R}}

\newcommand{\Wsp}{\mathcal{W}}
\newcommand{\inner}[2]{\langle #1, #2\rangle}
\newcommand{\norm}[1]{\lVert #1 \rVert}
\newcommand{\beff}{\beta_{\mathrm{eff}}}
\newcommand{\TC}{\mathsf{TC}^0}
\newcommand{\AC}{\mathsf{AC}^0}
\newcommand{\NC}{\mathsf{NC}^1}

\title{Strict Stability Limits Reliable Counting\\
with Test-Time Gradient Updates}
\author{%
  Yunhe Li\textsuperscript{1,}\thanks{Equal contribution.}\quad
  Tao Jiang\textsuperscript{2,}\footnotemark[1]\quad
  Haoyu Zhang\textsuperscript{3,}\footnotemark[1]\quad
  Linqi Song\textsuperscript{1,}\thanks{Corresponding author.}\\
  {\normalsize
    \textsuperscript{1}CityU HK\qquad
    \textsuperscript{2}UCAS\qquad
    \textsuperscript{3}UCSD}%
}
\hypersetup{pdfauthor={Yunhe Li, Tao Jiang, Haoyu Zhang, Linqi Song}}

\date{}

\makeatletter
\ifx\@author\@empty
  \def\@maketitle{%
    \newpage\null\vskip 2em
    \begin{center}{\LARGE\@title\par}\end{center}
    \par\vskip 1.5em}
\fi
\makeatother

\begin{document}
\maketitle

\begin{abstract}
A test-time training (TTT) layer can produce prediction errors that alternate in sign
and shrink with each repetition of the same input. We derive a length-independent bound on output switches at a fixed
positive readout margin for strictly stable layers with possibly nonconvex losses.
The layer can sustain only finitely many consecutive parity switches when the rounding
error per update stays below a sharp threshold. We then consider bounded stacks of these layers with continuous updates, convex
losses, and no momentum. Any automaton they encode with one separated state code for all input
lengths has an aperiodic transition monoid. When a stack also includes finite-state
attention, every simple group divisor of the encoded transition monoid divides the
transition monoid of some attention layer. We establish this divisibility for exact
joint codes and for separated invariant layerwise cells with finite control and a
joint decoder. We construct one TTT-Linear layer that composes reflections at the stability
boundary to solve the word problem for the symmetric group $S_5$. Four language models show near-chance balanced accuracy on modular counting over
16--64 moves and exceed the 50\% chance baseline on matched binary resets. We edit
a command for one of two lamps and query its state after the next flip. All four models show positive mean correct-answer log odds when the other lamp flips
and near-zero mean log odds when the queried lamp flips after the same delay. Qwen3.5-27B retains a positive mean
edit effect through the next toggle in a single-lamp test with 32--48 waits per gap.
The mean becomes negative when we mask attention to earlier moves.
\end{abstract}

\section{Introduction}
\label{sec:intro}

\begin{figure}[htbp]
\centering
\includegraphics[width=\linewidth]{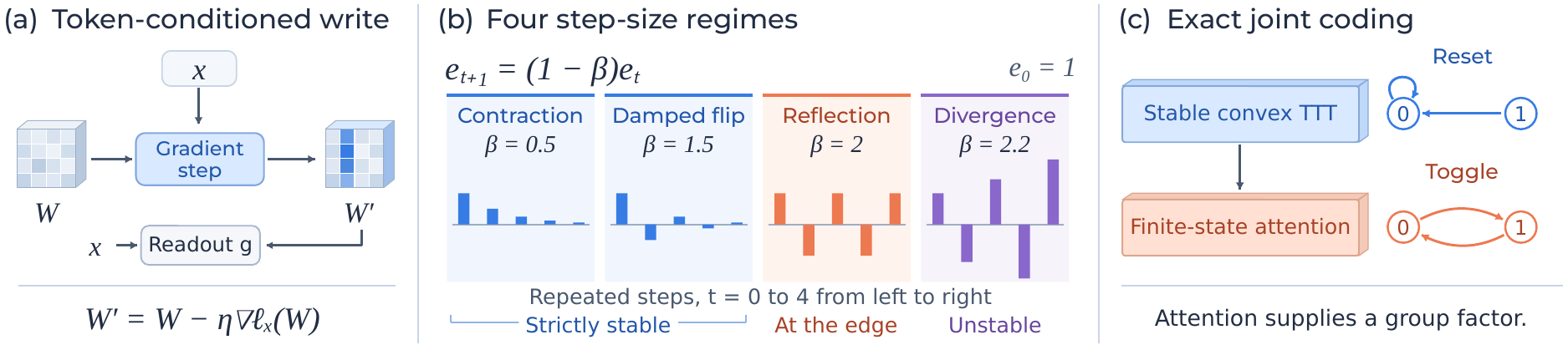}
\caption{\textbf{Gradient writes and state transitions.} (a) Token-conditioned write and readout. (b) Scalar residual $e_t=(1-\beta)^t$ on a common scale.
(c) In a hybrid with an exact joint code and strictly stable convex TTT updates without momentum, the recurrent layer can reset a bit. A persistent toggle requires a group divisor of order two in finite-state attention (Theorem~\ref{thm:hybrid}).}
\label{fig:overview}
\end{figure}

A lamp that starts off is on after an odd number of \texttt{flip} commands. We study how long a TTT layer can reliably track this parity in predictor weights that it updates by gradient descent at each token \citep{schmidhuber1992learning,sun2024learning,wang2025testtime}. We hold a unit-norm key and its target fixed in the delta rule for online regression \citep{widrow1960adaptive,schlag2021linear}. Each coordinate of the prediction error then follows $e_{t+1}=(1-\beta)e_t$ with step size $\beta$ (Figure~\ref{fig:overview}b). The error alternates in sign at both $\beta=1.5$ and $\beta=2$, so its sign records parity in exact arithmetic. The smaller step size halves the error magnitude at each update. Updates with the larger step size reflect the error about zero and keep the two predictions a fixed distance apart.

We compare flips with resets that specify the new state directly, matching sequence lengths and answer vocabulary. Three flips of an initially unlit lamp give the same answers as the resets \texttt{up}, \texttt{down}, \texttt{up}. We evaluate Qwen3.5-9B, Qwen3.5-27B, Kimi Linear, and RWKV-7 on sequences of 16--64 moves. Balanced accuracy for all four models is above chance on resets and near chance on both flips and modulo-three counting (Figure~\ref{fig:ic-run}). We then test whether the effect of one edit persists in a two-lamp task. We replace a red-lamp flip with a wait, flip either lamp after the same delay, and query the red lamp in both histories. All four models show positive mean correct-answer log odds after a blue flip and near-zero mean log odds after a red flip (Figure~\ref{fig:ic-edit}).

Qwen3.5 and Kimi Linear use gated variants of the delta rule \citep{yang2025gated,kimi2025linear,qwen2026qwen35}.
Other TTT layers train nonlinear predictors, use momentum, or update once per block of tokens
\citep{behrouz2025titans,zhang2025lact,vonoswald2025mesanet,loo2026parattt}. We define an effective step size that accounts for curvature, decay, and momentum. Strict stability keeps this step size a fixed margin below two across all inputs. The readout margin specifies how far apart outputs for different answers must stay. We hold this margin fixed and bound the number of output switches on a repeated input. We also determine exactly how long the scalar counter can track parity as its step size approaches two.

We extend the analysis to repetitions of an entire sequence because the inner loss can vary from one command to the next. We consider bounded stacks of strictly stable layers with continuous updates, convex losses, and no momentum. A stack that uses one separated state code at all input lengths can encode only aperiodic automata (Theorem~\ref{thm:starfree}). The stack eventually ends every repetition in the same encoded state. A persistent toggle under the hybrid coding assumptions of Section~\ref{sec:hybrid} requires a group divisor of order two in a finite-state attention monoid. A recurrent layer at the stability boundary can exchange two states with one reflection or follow a longer cycle with two. We vary the gate range and number of writes per token in four modulo-five counters. Only the two-write counter whose gate can approach the boundary achieves perfect accuracy on the final training batch (Figure~\ref{fig:synth}b).

\noindent We summarize our contributions as follows.
\begin{itemize}
  \item \textbf{Strict stability limits reliable counting.} We bound output switches on a repeated input at a fixed positive readout margin. Our length-independent bound requires neither convexity nor uniform contraction. A scalar counter with fixed signal and readout scales tracks parity for $\Theta(1/\delta)$ steps as the stability margin $\delta$ shrinks. Rounding allows only finitely many consecutive parity switches below a sharp per-update error threshold. Nearest-integer rounding can sustain parity indefinitely at the threshold (Theorems~\ref{thm:switch} and~\ref{thm:round}, Proposition~\ref{prop:margin}).
  \item \textbf{Stable hybrids inherit their simple group divisors from attention.} The strictly stable convex stacks above can encode only aperiodic automata (Theorem~\ref{thm:starfree}). We analyze hybrids with exact joint codes or separated invariant layerwise cells (Theorem~\ref{thm:hybrid}). Each simple group divisor of the encoded transition monoid must divide the monoid of some finite-state attention layer. One TTT-Linear layer at the stability boundary solves the $\NC$-hard $S_5$ word problem with one squared-loss gradient step per transposition (Theorem~\ref{thm:edge}).
  \item \textbf{Retaining and updating an edited bit.} All four models show a positive mean edit effect after the other lamp flips and a near-zero effect after the edited lamp flips at the same delay. We mask attention to earlier moves in Qwen3.5-27B on single-lamp trials with 32--48 waits per gap. The mean effect changes from positive to negative after a flip and remains largely intact after a wait (Section~\ref{sec:exp}).
\end{itemize}

\section{Related Work}
\label{sec:related}

Fast-weight networks store recent inputs in their weights
\citep{schmidhuber1992learning,ba2016using}. The delta rule updates the weights to correct
the value predicted for a key \citep{widrow1960adaptive,schlag2021linear}. TTT fits a linear predictor or an MLP to the input sequence
\citep{sun2024learning}. Longhorn derives its update from an associative recall objective
\citep{liu2024longhorn}, and test-time regression and MIRAS classify updates by loss and retention rule
\citep{wang2025testtime,behrouz2025miras}. Some binding rules reduce to learned linear
attention \citep{liu2026binding}. Gated linear attention and Gated DeltaNet retain part of the previous state through gating \citep{yang2024gla,yang2025gated}. Titans accumulates past gradients through momentum
\citep{polyak1964some,behrouz2025titans}, ATLAS fits a window of inputs
\citep{behrouz2025atlas}, and LaCT updates on batches of tokens \citep{zhang2025lact}.
MesaNet uses conjugate gradients for regression \citep{vonoswald2025mesanet},
while ParaTTT parallelizes gradient updates to deep memory networks \citep{loo2026parattt}.
Studies of training dynamics relate the step size to the largest Hessian eigenvalue
\citep{cohen2021gradient,damian2023self}. We train our controlled models with AdamW
\citep{loshchilov2019adamw} and analyze the inner step size at inference.

Parity requires a model to distinguish even and odd counts after each toggle.
Finite-precision recurrent networks can learn counting rules \citep{weiss2018practical}.
The $\TC$ upper bounds for diagonal SSMs and log-precision transformers do not rule out parity \citep{merrill2024illusion,merrill2023parallelism}.
In a linear recurrence, a negative eigenvalue permits sign alternation along its eigenvector \citep{sarrof2024expressive,grazzi2025unlocking}. One reflection can exchange
two states, and compositions of reflections within a token can generate longer cycles
\citep{grazzi2025unlocking,siems2025deltaproduct}. Noise can reduce the separation between recurrent states \citep{maass1998effect,maass1999analog}. If an affine return map
fixes each state code, \citet{chung2026error} show that errors in directions spanned by
differences between codes persist under that map. When tracking must tolerate every perturbation within a fixed positive per-step budget,
\citet{brandoit2026length} show that affine recurrences can robustly realize only definite automata. On sufficiently
long inputs, the state of such an automaton depends only on a bounded suffix. Deterministic rounding
can sustain parity in a Gated DeltaNet with nonnegative spectrum \citep{petty2026statebench}.
For a channel close to a certified group representation,
\citet[Proposition~3]{shikder2026symmetry} bound the length over which the readout remains
correct. For strictly stable gradient updates, we bound switches between separated outputs. Below a sharp
per-step error threshold, the number of consecutive parity switches remains finite. At the
threshold, nearest-integer rounding can sustain parity indefinitely.

A regular language is star-free exactly when its syntactic
monoid contains no nontrivial subgroup \citep{schutzenberger1965finite,mcnaughton1971counter,straubing1994finite}.
Under saturated fixed-width arithmetic with monotone rounding,
\citet{alsmann2026temporal} construct nonnegative diagonal SSMs for all
star-free languages and show that the output eventually becomes constant on a repeated letter. Sign or tanh cascades with positive recurrent weights
\citep{knorozova2024cascades} and strictly masked unique-hard attention without
positional embeddings \citep{yang2024masked} recognize the star-free languages.
Fixed-precision soft attention captures a smaller temporal-logic fragment
in the model of \citet{li2025characterizing}. \citet{nowak2026algebraic} use
wreath products \citep{krohn1965algebraic} to relate arithmetic operations to the expressive power of recurrent networks. For a multiplicative channel with reachable states in a compact
set of invertible elements, \citet{shikder2026symmetry} show that any group that a continuous readout
tracks exactly is a quotient of the closure of the reachable set.
\citet{santoni2026yggdrasil} tracks $S_5$ in a single Yggdrasil layer by selecting one
permutation per token. The word problem for $S_5$ is $\NC$-hard \citep{barrington1989bounded}.
We use averaged maps \citep{bauschke2017convex,combettes2015compositions} to
trace simple group divisors to attention under the conditions of
Section~\ref{sec:hybrid}. At the stability boundary, a recurrent gradient
write can itself implement each generating transposition.

Experiments on formal languages show that models can exploit shortcuts at training lengths \citep{deletang2023neural,liu2023transformers}. For example,
transformers can use permutation parity to narrow the possible answers without
recovering the full permutation \citep{li2025trackstate}. The flip-flop task
tests whether a stored value survives until the next overwrite \citep{liu2023flipflop},
while StateBench compares pretrained models on tasks from different algebraic classes
\citep{petty2026statebench}. In Qwen3.5, \citet{cheng2026divide} trace how
recurrent layers construct keys that allow attention to retrieve the corresponding values.
\citet{mouseli2026computation} find that additional reasoning helps an agent revise
its action when a file-lock toggle invalidates an earlier note. We audit the gate ranges in publicly available fast-weight
checkpoints \citep{yang2024fla}. Qwen3-Next
uses the standard sigmoid gate \citep{hf2026qwen3next}. In Qwen3.5 and Kimi Linear hybrids
\citep{qwen2026qwen35,kimi2025linear} and in RWKV-7 \citep{peng2025rwkv7,rwkv2026g1l},
we match the correct answers across resets and toggles and track an edit across a fixed delay.
Paired and unmatched quotation marks in WikiText-103 \citep{merity2017pointer}
extend this comparison to natural text. We restrict attention in a hybrid and clamp negative
eigenvalues in RWKV-7 to identify which components carry information about each edit.

\section{Gradient updates and readout margins}
\label{sec:setup}

At each token, the predictor receives an input $x$ and updates the fast weights $W$ that
it carries to the next token. We write $\Sigma$ for the finite input alphabet and $\Wsp$
for the Euclidean space of fast weights. For matrix-valued weights, we use the Frobenius norm.

\begin{definition}[TTT layer]
\label{def:ttt}
Given initial weights $W_0$, inner losses $\ell_x:\Wsp\to\RR$, step sizes
$\eta(x)>0$, decay gates $\alpha(x)\in(0,1]$, momentum $\mu\in[0,1)$
and a readout $g$, a TTT layer computes the update and output at position $t$ from the equations
\begin{align}
  M_t &= \mu M_{t-1} - \eta(x_t)\nabla\ell_{x_t}(W_{t-1}), \label{eq:mom}\\
  W_t &= \alpha(x_t)W_{t-1}+M_t,\qquad o_t=g(W_t,x_t). \label{eq:state}
\end{align}
\end{definition}

Setting $\alpha=1$ and $\mu=0$ recovers a standard gradient step for a linear predictor
or an MLP \citep{sun2024learning}. The decay gate controls how much of the previous
state the layer retains \citep{yang2025gated,yang2024gla}. Momentum carries a fraction
of the previous update into the current step \citep{polyak1964some,behrouz2025titans}.

\begin{assumption}[Regularity]
\label{ass:reg}
For each $x$, $\ell_x$ is differentiable, $L_x$-smooth, and bounded below.
The readout $g(\cdot,x)$ is $\Lambda$-Lipschitz on the bounded set of reachable weights.
We assume a uniform bound on the loss gap,
$B:=\sup_x(\sup_{W\ {\rm reachable}}\ell_x(W)-\inf_W\ell_x(W))<\infty$.
\end{assumption}

\begin{definition}[Effective step size and stability margin]
\label{def:beff}
The \emph{effective step size} of a TTT layer at input $x$ is
\begin{equation}
  \beff(x) \;:=\; \frac{\eta(x)L_x + \big(1-\alpha(x)\big)}{1-\mu}.
\end{equation}
The layer is \emph{$\delta$-strictly stable} if $\sup_x \beff(x) \le 2-\delta$ for
some $\delta>0$, and operates \emph{at the edge of stability} if $\beff(x)=2$ for
some $x$.
\end{definition}

Strict stability in Definition~\ref{def:beff} bounds the effective step size below a
sufficient threshold for descent on a fixed input, accounting for curvature, decay, and momentum (Lemmas~\ref{lem:decay}
and~\ref{lem:hb}). With momentum, a trajectory can also converge outside this regime
(Remark~\ref{rem:regime-main}). For the scalar delta rule in Figure~\ref{fig:overview}b,
the effective step size equals $\beta$.

\begin{example}[Gated DeltaNet]
\label{ex:gdn}
When the gated delta rule applies decay to the entire transition
\citep{yang2025gated}, the linear part $\alpha(I-\beta\hat k\hat k^\top)$
has eigenvalue $\alpha(1-\beta)$ in the key direction. Sigmoid gates $0<\alpha,\beta<1$
give $\beff=1-\alpha(1-\beta)<1$ and a stability margin of at least one.
Allowing $\beta=2\sigma(\cdot)$ lets the effective step approach two
\citep{grazzi2025unlocking}. Applying decay separately changes this eigenvalue to
$\alpha-\beta$ (Remark~\ref{rem:placement}).
\end{example}

To read the lamp state reliably, we require a positive minimum distance between outputs
for different answers, regardless of prefix length. We denote this readout margin by $D_o$
and use $\delta$ for the stability margin of the update.

\begin{definition}[Computation with margin]
\label{def:margin}
Let $f:\Sigma^*\to Y$ with $Y$ finite. A layer \emph{computes $f$ with readout margin
$D_o$ up to length $n$} if there are pairwise $D_o$-separated decision regions
$\{R_y\}_{y\in Y}\subset\RR^d$ with $o_t\in R_{f(w_{1:t})}$ for every
$w\in\Sigma^{\le n}$ and every prefix $w_{1:t}$.
\end{definition}

\section{Counting bounds under strict stability}
\label{sec:stable}

\subsection{Movement required for an output switch}
We follow a prompt with enough copies of the toggle command to fill the local input
window. The weights can still depend on the prompt, but each subsequent update uses the
same loss.

\begin{assumption}[Local dependence of the layer input]
\label{ass:local}
For some window length $w_0$, the layer input $x_t$ depends on
$\sigma_{t-w_0+1:t}$ alone.
\end{assumption}

\begin{lemma}[Movement budget]
\label{lem:budget}
Fix a local input $x$ in a $\delta$-strictly stable TTT layer satisfying
Assumption~\ref{ass:reg}. Let $B_x$ bound the initial energy gap for a sequence of
updates with fixed input $x$, including decay and incoming momentum as in
Appendix~\ref{app:budget-proof}. Then the squared update lengths satisfy
\begin{equation}
 \sum_{t\ge0}\norm{W_{t+1}-W_t}^2
 \le K_x:=\frac{2\eta(x) B_x}{(1-\mu)\delta}.
\end{equation}
For $L_x>0$ this also gives $K_x\le4 B_x/(L_x\delta)$.
\end{lemma}

Once the window fills, $K_x$ bounds the sum of squared update lengths over the remaining
sequence. Since each switch requires a minimum displacement at a fixed readout margin,
we can bound the total number of switches independently of sequence length.

\begin{theorem}[Bounded switching]
\label{thm:switch}
Suppose a $\delta$-strictly stable TTT layer satisfies Assumptions~\ref{ass:reg}
and~\ref{ass:local} and computes $f$ with readout margin $D_o>0$. On the
repeated-symbol suffix of $u\sigma^n$, the number of label changes between consecutive
outputs satisfies
\begin{equation}
 N_{\mathrm{switch}}\le w_0+K_{x_\sigma}\Lambda^2/D_o^2 ,
\end{equation}
where $x_\sigma$ is the input after the window fills with $\sigma$.
\end{theorem}

A layer can retain one answer across a long delay. On a repeated input, however, it
can switch between reliably separated answers only finitely many times. Requiring a larger readout margin lowers this upper bound.

In Figure~\ref{fig:overview}b, the scalar residual continues to change sign after its
magnitude falls below the readout threshold. For this trajectory, we can compute the
last prefix at which the readout still distinguishes even and odd counts.

\begin{figure}[htbp]
\centering
\includegraphics[width=.88\linewidth]{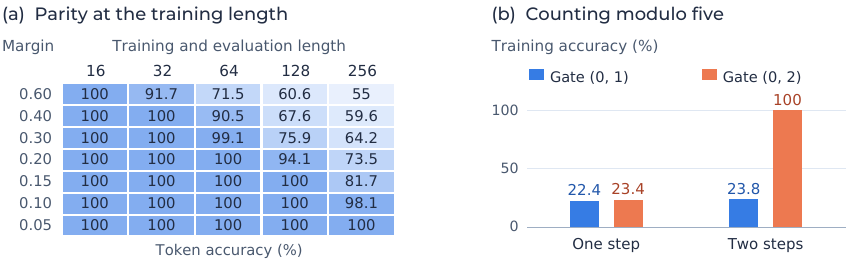}
\caption{\textbf{Counting in trained layers.} (a) Mean held-out parity accuracy by margin and length.
(b) Median modulo-five training accuracy ($20\%$ chance).
Tables~\ref{tab:e1h} and~\ref{tab:e7} report SDs across three seeds.}
\label{fig:synth}
\end{figure}

\begin{proposition}[Readable parity length for a scalar update]
\label{prop:margin}
Let $x_t=(-(1-\delta))^t A$ with $0<\delta<1$ and $A>D_o/2>0$.
With fixed readout regions $(-\infty,-D_o/2]$ and $[D_o/2,\infty)$, the maximum
length for which the readout reports parity correctly on every prefix is
\[
 n=\left\lfloor\frac{\log(2A/D_o)}{-\log(1-\delta)}\right\rfloor .
\]
Thus $n=\Theta(1/\delta)$ as $\delta\downarrow0$ at fixed $A/D_o$.
This orbit attains the movement budget of Lemma~\ref{lem:budget}.
\end{proposition}

\citet[Corollary~F.14]{brandoit2026length} derive a related bound from geometric decay.
They study tasks in which two distinct initial states must remain distinguishable after
arbitrarily long common suffixes. For uniformly contractive affine updates with rate
$\kappa<1$, they bound the length for which a model can guarantee correct tracking under
all admissible per-step perturbations. Setting $\kappa=1-\delta$ gives the same factor
$1/[-\log(1-\delta)]$ in both bounds. At fixed scale ratios, this factor grows in
proportion to $1/\delta$ as the stability margin shrinks. In
Proposition~\ref{prop:margin}, we identify the last readable prefix of one noiseless
alternating trajectory at a fixed readout margin. Theorem~\ref{thm:switch} also bounds
switches for updates that lack a uniform contraction rate.

\begin{corollary}[Counting on a repeated letter]
\label{cor:nogroup}
Under Theorem~\ref{thm:switch}, no fixed readout margin suffices at all lengths
for parity, counting modulo any $m\ge2$, or the identity word problem of any
nontrivial finite group.
\end{corollary}

For the identity word problem, the readout reports whether the product of the input
group elements equals the identity. The answer is binary for any group size.

\subsection{Observable counting length}
\label{sec:exp:margin}
We train parity counters on mixed input sequences, matching the training and test
lengths for each setting in Figure~\ref{fig:synth}a. At short lengths, we find
near-perfect accuracy at every margin we test. As sequences grow longer, layers
closer to the stability boundary maintain high accuracy over a wider range of lengths.
The inverse stability margin explains much of this dependence on length
(Appendix~\ref{app:res:margin}). The experiment measures token accuracy in trained
layers. Proposition~\ref{prop:margin} identifies the last prefix with a reliable
readout along a fixed scalar trajectory.

With independent noise at each write, the scalar signal retains its amplitude at the
stability boundary as noise accumulates. Below the boundary, the signal also decays.
For centered noise with standard deviation $\varepsilon$, we compute the last step
at which the signal-to-noise ratio exceeds a fixed threshold. This length scales as
$\varepsilon^{-2}$ at the boundary and as $\log(1/\varepsilon)$ for fixed
$0<\delta<1$ (Appendix~\ref{app:noise-proof}). At $\varepsilon=.02$, we observe
parity accuracy above the cutoff for over a thousand tokens at the boundary and
for only tens of tokens at $\delta=.1$ (Appendix~\ref{app:audit}).

\noindent\textbf{A threshold for deterministic rounding.}
In the independent-noise model, we draw a fresh perturbation at each write.
Deterministic rounding gives the same error whenever the stored weights and input
recur. Repeated errors can therefore sustain alternation between two states.
For a fixed input and zero momentum, write the implemented update as
$W_{t+1}=W_t-\eta\nabla F(W_t)+r_t$, where $F$ includes the decay penalty, if present, and
$\|r_t\|\le r$. Let $a=1-\eta L_F/2>0$, and let $B_0$ be the initial loss
gap. With readout error at most $e_o<D_o/2$ and $\Lambda>0$, put
$h=(D_o-2e_o)/\Lambda$. By Theorem~\ref{thm:round}, the number of consecutive
parity flips satisfies
\[
 n\le \frac{\eta B_0}{h(ah-r)}\qquad(r<ah).
\]
At the threshold $r=ah$, nearest-integer rounding can sustain parity indefinitely.
For example, the exact update $w\mapsto-0.75w$ reduces the magnitude at each step, while rounding each
write from $w_0=1$ makes the stored value alternate between $1$ and $-1$.
When successive required answers differ and the readout operates every $k$ writes,
$r<ah/k$ suffices for a finite bound. A finite sum of squared write errors also bounds the number
of switches when they occur at irregular intervals. We give the momentum case in Appendix~\ref{app:round}.
To measure the error in an implementation, we compare the stored and reference
updates at the same weights and input.

\noindent\textbf{Output variation with depth.}
Even when the same letter repeats, the evolving state of a lower layer can change the
input to the next layer. We therefore bound the total variation of the output at depth
$d$ over $n$ copies of the letter. Under
uniform frozen-input descent, input-Lipschitz energies and jointly Lipschitz
readouts, this variation grows at most as
$O(n^{1-2^{-d}})$ for fixed depth $d$ (Theorem~\ref{thm:depth}). Sublinear variation rules out indefinite toggling at a fixed readout margin.

\section{Composition of gradient writes}
\label{sec:composition}

\subsection{Aperiodicity of convex gradient updates}
When a word contains several distinct letters, the loss can change at each step
(Remark~\ref{rem:single}). Repeating the entire word can reveal a cycle that does
not occur when any one letter repeats. We analyze the action of the word on memory
by encoding the states of a finite automaton in the weights.

\begin{definition}[$\varepsilon$-coding an automaton]
\label{def:coding}
Let $A=(Q,\Sigma,\cdot,q_0,F)$ be an accessible deterministic finite automaton with
accepting states $F$ and transition monoid $M(A)$. Consider a code $c:Q\to\Wsp$ with
$D_{\min}\le\norm{c(q)-c(q')}\le D_{\max}$ for $q\ne q'$ and $2\varepsilon<D_{\min}$.
A layer \emph{$\varepsilon$-codes $A$ up to length $n$} if there exists such a code for
which $\norm{W_{|w|}-c(q_0\cdot w)}\le\varepsilon$ for every $w\in\Sigma^{\le n}$.
The code $c$ must be independent of both the horizon $n$ and the word length $|w|$.
\end{definition}

For a stack, $W$ includes all persistent layer states, including those of attention
layers. We use the same code at every length. The letter is the only external input,
so any positional clock with memory forms part of the joint state.

With convex inner losses and no momentum, strictly stable updates are averaged maps, a property we use to analyze their compositions. We call a map $T$ $\kappa$-averaged
if $T=(1-\kappa)\mathrm{Id}+\kappa N$, where $0<\kappa<1$ and $N$ is nonexpansive
\citep{bauschke2017convex}. Thus $T$ moves each state a fraction $\kappa$ of the
distance toward its image under $N$. Nonexpansiveness means that $N$ cannot increase the distance between states.

\begin{lemma}[Stable steps are averaged]
\label{lem:avg}
If $\ell_x$ is convex and $L_x$-smooth, $\mu=0$ and $0<\beff(x)<2$, then
$T_x := \alpha(x)\,\mathrm{Id}-\eta(x)\nabla\ell_x$ is $\tfrac{\beff(x)}{2}$-averaged.
Any finite composition of these writes remains averaged, with parameter strictly
below one \citep{combettes2015compositions}. We give the composition rule in \eqref{eq:additive}.
\end{lemma}

For a single layer, we can therefore represent the action of any fixed sequence of
inputs by one averaged map. To determine whether the layer can sustain a cycle, we
consider the action of that map on a finite invariant set.

\begin{lemma}[Averaged maps act trivially on finite sets they permute]
\label{lem:perm}
Let $T$ be $\kappa$-averaged with $\kappa<1$ and let $S\subset\Wsp$ be finite with
$T(S)=S$. Then $T|_S=\mathrm{Id}$.
\end{lemma}

A word that permutes two code points must therefore fix both. We next allow the inputs
to each upper layer to depend on the lower layers, and the weights to vary within a
fixed distance of each code point.

\begin{theorem}[Aperiodicity of automata encoded by strictly stable convex TTT]
\label{thm:starfree}
Consider a bounded stack of strictly stable TTT layers with convex losses and zero
momentum, together with token-wise maps. Suppose each letter induces a continuous
map on the closure of the reachable set. If the joint state codes $A$ at every
length with $2\varepsilon<D_{\min}$, then $M(A)$ is aperiodic and $A$ recognizes a
star-free language. The continuity condition holds automatically for an exact joint
code or a single symbol-driven layer.
\end{theorem}

\citet[Theorem~4]{sarrof2024expressive} show that finite-precision SSMs with
nonnegative diagonal gates can predictively model a regular language at all lengths
if and only if the language is star-free. In Theorem~\ref{thm:starfree}, we derive
the upper bound from the geometry of convex gradient updates. The weights can vary
over a bounded subset of Euclidean space, and a single update can reverse the sign
of a coordinate. Under the separated coding assumption, repeating a fixed word
eventually leaves the encoded state unchanged
\citep{schutzenberger1965finite,mcnaughton1971counter}, even if the weights continue
to move within the corresponding region. For example, the memory can record whether
a letter has occurred and retain that bit through arbitrarily many identity updates.
In Appendix~\ref{app:star-proof}, we extend the regular-language bound to continuous
readouts with separated decision regions, without requiring state prototypes.

\subsection{Group divisors in hybrid stacks}
\label{sec:hybrid}
Attention can make earlier tokens available to later writes. To locate reversible
transitions in a hybrid, we consider the \emph{transition monoid} $M(A)$, the set of state transformations
that words induce, with composition as the operation. If a word persistently
toggles two encoded states, a group of order two divides this monoid.

A group \emph{divides} a transition monoid if it is a homomorphic image of a
submonoid. In that case, we can represent each group element by one or more state
transformations while preserving composition. A nontrivial group is \emph{simple}
if its only normal subgroups are the trivial subgroup and the group itself.

\begin{assumption}[Finite-state attention]
\label{ass:attn}
At the operating precision, each attention layer implements a sequential transduction with finitely many states.
Let $M_j$ denote the transition monoid of the $j$-th such layer.
\end{assumption}

This assumption requires a finite set of states that summarizes all information
about the past relevant to future outputs. A growing key--value cache can have
unbounded state even when it stores each entry at fixed precision.

\begin{theorem}[Simple group divisors of hybrid stacks]
\label{thm:hybrid}
Consider a cascade of strictly stable TTT layers with convex losses and $\mu=0$,
token-wise maps, and finite-state attention layers. If the joint state encodes $A$
exactly at every length, then every simple group divisor of $M(A)$ divides the
transition monoid $M_j$ of some attention layer.
More precisely, $M(A)$ divides a wreath product whose factors are the attention monoids $M_j$ and aperiodic monoids.
If all $M_j$ are aperiodic, $L(A)$ is star-free. These conclusions also hold for
separated invariant layerwise cells with finite control and a joint decoder
(Appendix~\ref{app:hybrid}).
\end{theorem}

A recurrent layer can retain or overwrite a bit. Under our coding assumptions, persistent toggling in a hybrid
requires a group divisor of order two in attention (Figure~\ref{fig:overview}c). For approximate
codes, the separated cells must respect the updates at each layer. A bound on the
joint-state error alone would allow an upper layer to recover parity from a decaying
signal (Appendix~\ref{app:hybrid}).

\begin{corollary}[Simple factors of a group word problem]
\label{cor:hybrid}
If a hybrid satisfying Theorem~\ref{thm:hybrid} codes an automaton recognizing
the identity word problem of a finite group $G$, each composition factor
of $G$ divides some attention monoid. In particular, tracking $S_5$ requires an attention
layer whose transition monoid has $A_5$ as a divisor.
\end{corollary}

Qwen3.5 and Kimi Linear combine attention with recurrent updates that, in exact
arithmetic, are averaged with respect to a common Euclidean norm
(Example~\ref{ex:gdn} and Appendix~\ref{app:res:prod}). In Section~\ref{sec:exp},
we restrict attention in a hybrid model and measure the effect of an edit after a
delay and after another toggle of the same bit.

\subsection{Permutations at the stability boundary}
\label{sec:escapes}
\label{sec:escape}
At the boundary, the scalar write in Figure~\ref{fig:overview}b flips a bit
without reducing its amplitude. In higher dimensions, one recurrent update
can exchange two coordinates while preserving all remaining coordinates.

\begin{theorem}[Permutations at the stability boundary]
\label{thm:edge}
A TTT-Linear layer with squared loss, $\alpha=1$, $\mu=0$, $v=0$ and
$\beff=2$ implements $W\mapsto W(I-2\hat k\hat k^\top)$, a Householder reflection.
(i) With one step per token, the layer solves the word problem for $S_5$ generated by transpositions,
which is $\NC$-hard under $\AC$ reductions.
(ii) A rank-$r$ objective realizes a reflection with any $r$-dimensional
negative eigenspace. Two steps of independently chosen ranks realize any
permutation of a standard-basis code.
\end{theorem}

In the $\NC$-hard $S_5$ task, each letter swaps two objects, and the readout tests
whether all five return to their initial positions
\citep{barrington1989bounded}. To track $S_5$, \citet{shikder2026symmetry} combine
sign and quaternion channels, and \citet{santoni2026yggdrasil} uses a single layer
of permutation experts. We implement each transposition with one gradient step on
a squared loss at $\beff=2$. \citet{grazzi2025unlocking} construct a swap with one
reflection and a cyclic shift with two. \citet{chung2026error} identify the same
condition under which a delta-rule update gives a Householder reflection. At this step size, our strict stability bound ceases to apply.
DeltaProduct composes generalized Householder transformations within a token \citep{siems2025deltaproduct}. We next
characterize the cycles a single update can realize and the additional cycles
that two reflections permit.

\begin{corollary}[Order of a single-step action]
\label{cor:order}
For a normalized key, the one-step linear update
$R=I-\beta\hat k\hat k^\top$ has eigenvalues $1$ and $1-\beta$.
Any finite-order action of this update on the code has order at most two.
One step per symbol cannot implement the generator of $\mathbb{Z}_m$ for $m\ge3$.
At $\beff=2$, two reflections compose to a rotation by twice the angle between
the reflection normals and can realize any such cycle. For linearly independent reflection normals and
$\beff=2-\delta$, $0<\delta<1$, the repeated two-step update strictly contracts their
span and scales area in that plane by $(1-\delta)^2$ per token.

\end{corollary}

\noindent\textbf{Learned gates and modular transitions.}
We compare the learned gate values on tasks that require repeated state changes
with those on tasks that permit overwriting the state. For parity and $S_5$,
the gates approach the stability boundary as training accuracy rises. Across
parity alphabets, the frequency of near-boundary writes tracks the toggle
frequency. For recall and flip-flop, the gates move away from the
boundary even when we initialize them close to it (Appendix~\ref{sec:exp:edge}).

For modulo-five counting, we vary both the gate range and the number of writes per
token. With the extended range, accuracy on the final training batch stays near
chance with one write and reaches $100\%$ with two (Figure~\ref{fig:synth}b). With
the narrower range, even the two-write layer stays near chance. One reflection
can exchange two states. With two reflections, the layer can advance around a
five-state cycle at the stability boundary. We give the experimental protocols
and numerical checks in Appendices~\ref{app:exp} and~\ref{app:audit}.

\section{Experiments}
\label{sec:exp}

After varying the update rule in controlled layers (Sections~\ref{sec:exp:margin}
and~\ref{sec:escape}), we test state tracking in four open-weight language models. Qwen3.5-9B, Qwen3.5-27B, and Kimi Linear
combine recurrent layers with attention \citep{qwen2026qwen35,kimi2025linear}.
RWKV-7 uses recurrence alone \citep{peng2025rwkv7,rwkv2026g1l}.

On permutation tasks, \citet{li2025trackstate} found that transformers can use
parity to narrow the set of possible answers. In a file-lock task,
\citet{mouseli2026computation} tested how access to earlier reasoning affects the
next action after the lock changes state. We compare different commands that produce the same sequence of correct
answers. We then edit one command and measure its influence on later answers.

\subsection{Updating and overwriting a bit}
\label{sec:exp:ic}

In \textsc{lamp}, a \texttt{flip} command reverses the current bit and a
\texttt{wait} command preserves it. In \textsc{switch}, alternating \texttt{up}
and \texttt{down} commands set the bit directly. We match the correct answers,
answer vocabulary, and token counts across tasks. We also evaluate a three-state
counter, \textsc{dial}, in which each \texttt{turn} advances the dial by one position.

Each prompt gives the rules and twelve demonstrations of one to six moves,
with answers balanced across states. We vary the number of moves and intervening
waits and score the single-token answers in float32.
Sequences longer than six moves test extrapolation beyond the demonstrations
(Appendix~\ref{app:exp:ic}).

\begin{figure}[htbp]
\centering
\includegraphics[width=.96\linewidth]{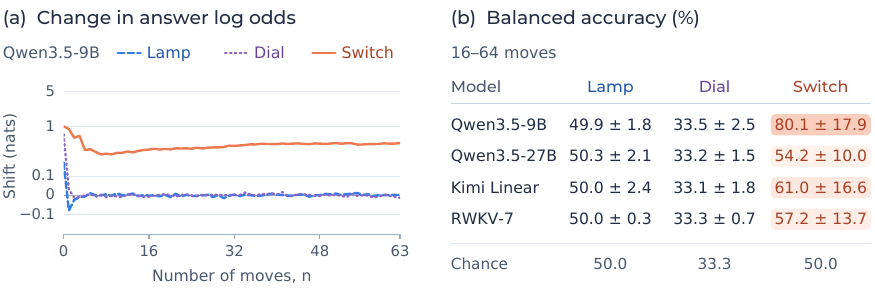}
\caption{\textbf{Counting and overwriting.} (a) Mean change in answer log odds
between successive sequence lengths for Qwen3.5-9B. (b) Balanced accuracy over
16--64 moves (mean $\pm$ SD across 64 demonstration blocks). We insert eight waits after each move.}
\label{fig:ic-run}
\end{figure}

At 16--64 moves, all four models score near chance on both counting tasks and
above chance on the matched resets. Accuracy on resets also varies more across
demonstration blocks (Figure~\ref{fig:ic-run}b). We report balanced accuracy
so that each state contributes equally. For example, a model that always gives
the same answer on \textsc{dial} is correct at every third length.

After about ten moves, we see little mean change in the answer log odds of
Qwen3.5-9B after another flip or turn. A reset still shifts the log odds
toward the state it specifies
(Figure~\ref{fig:ic-run}a). Even when the model loses count, an earlier edit
may still influence its output. We test this possibility with paired edits.

\subsection{Persistence of a single edit}
\label{sec:exp:prod}

We test memory for an earlier edit in 948 WikiText-103 paragraphs
\citep{merity2017pointer}. We select a word before the first opening quotation
mark and either insert one unmatched mark before the word or enclose the word
in quotation marks. The two passages have identical tokens from the original
opening mark onward. The number of quotation marks before that opening mark is odd in the first
version and even in the second. We score the original
closing mark in both versions. All four models give the closing mark a higher mean NLL after
the unmatched insertion (Table~\ref{tab:prod-parity}).
The difference persists in passages with at least 49 words between the edit and
the closing mark (Figure~\ref{fig:quote-distance}).

\begin{table}[htbp]
\centering\small
\setlength{\tabcolsep}{4pt}
\caption{Closing-quote NLL after an unmatched insertion minus NLL after a paired
insertion (nats, mean $\pm$ SD across 948 paragraphs).
For each paragraph, $\Delta$ subtracts the recurrence-cut score from the
attention-cut score (hybrids) or the at-quotes score from the elsewhere score (RWKV-7).}
\label{tab:prod-parity}
\begin{tabular}{@{}lrrrr@{}}
\toprule
Hybrid & Full & Attn.\ cut & Recur.\ cut & $\Delta$\\
\midrule
Qwen3.5-9B  & $.585{\pm}.744$ & $.472{\pm}.700$ & $.047{\pm}.102$ & $.426{\pm}.699$ \\
Qwen3.5-27B & $.321{\pm}.601$ & $.239{\pm}.486$ & $.059{\pm}.111$ & $.181{\pm}.475$ \\
Kimi Linear & $.305{\pm}.611$ & $.255{\pm}.577$ & $.040{\pm}.099$ & $.216{\pm}.565$ \\
\midrule
 & Full & Elsewhere & At quotes & $\Delta$\\
\midrule
RWKV-7 & $.323{\pm}.714$ & $.320{\pm}.707$ & $.263{\pm}.586$ & $.058{\pm}.285$ \\
\bottomrule
\end{tabular}
\end{table}

To trace the edit, we either restart the recurrence and its convolution or mask
attention to earlier passage tokens at the start of the common suffix. In all three hybrids, masking
attention preserves most of the NLL difference, whereas restarting recurrence
removes most of it. Combining the two interventions reduces the difference to
nearly zero. In RWKV-7, clamping negative eigenvalues at quotation marks and
their immediate successors reduces the NLL difference while changing fewer
than one in five hundred transitions. Applying the clamp at other
positions has little effect on the difference (Table~\ref{tab:app-prod-parity}).

\paragraph{Edit retention across state updates.}
In \textsc{lamp2}, we edit one move and then query the red lamp after flipping
either the red lamp or a blue one. The two histories $A,B$ differ only in the
edited move, a red toggle in one and a wait in the other. To each history we
append the same $k$ red toggles or the same $k$ blue toggles, with wait counts
drawn uniformly from $[g,3g/2]$. We match token positions, token counts, and
demonstrations across conditions. The correct answers $a,b$ for the two
histories are distinct. Each red toggle exchanges the correct answers, whereas
a blue toggle preserves both. We measure the effect of the edit by the mean
log odds of the correct answer relative to the alternative, in nats,
\[
 E=\tfrac12\left[\log\frac{p(a\mid A)}{p(b\mid A)}
                   +\log\frac{p(b\mid B)}{p(a\mid B)}\right].
\]
A model that assigns both histories the same answer distribution has $E=0$,
even if it consistently favors one lamp state. A positive value means that changing the history shifts the relative log odds
toward the corresponding correct answer.

\begin{figure}[htbp]
\centering
\includegraphics[width=.55\linewidth]{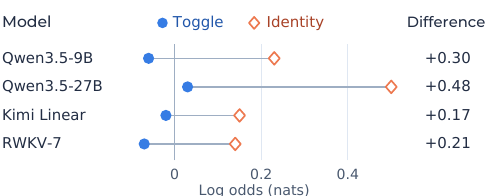}
\caption{\textbf{Single edits in \textsc{lamp2}.} Mean correct-answer log odds
with 32--48 waits per gap. A blue toggle preserves the queried bit
(identity), and a red toggle reverses it. Table~\ref{tab:ic-edit} gives paired SDs.}
\label{fig:ic-edit}
\end{figure}

After a blue toggle, the mean edit effect is positive in all four models.
After a red toggle at the same delay, it falls close to zero
(Figure~\ref{fig:ic-edit}). With subsequent moves that preserve the queried bit, the
preference declines more gradually. In the single-lamp task,
Qwen3.5-27B retains the edit through several toggles at short delays. At the
longest delay, its positive edit effect disappears after the first toggle
(Appendix~\ref{app:res:ic}).

\subsection{Edit retention in attention and recurrent layers}
\label{sec:exp:ckpt}

\begin{figure}[htbp]
\centering
\includegraphics[width=.62\linewidth]{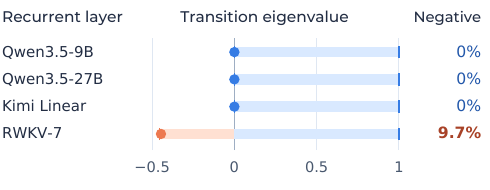}
\caption{\textbf{Recurrent transition spectra on WikiText-103.} Bands show
theoretical eigenvalue ranges and dots show observed minima. Percentages give
the fraction of token--head transitions with a negative eigenvalue
(Table~\ref{tab:prod-gates}).}
\label{fig:spectra}
\end{figure}

Of the 33 publicly available fast-weight checkpoints we surveyed
\citep{yang2024fla}, only one uses the extended gate range
(Appendix~\ref{app:res:ckpt}). For the four language models, we compute the minimum eigenvalue of the recurrent transition at each
head and layer on 65,536 WikiText-103 tokens. The Qwen3.5 and
Kimi Linear update rules imply nonnegative eigenvalues in exact arithmetic. We find
negative eigenvalues only in RWKV-7, where the smallest observed value lies
near the lower bound in Proposition~\ref{prop:rwkv} (Figure~\ref{fig:spectra}).

On associative recall, \citet{cheng2026divide} traced how recurrent layers
construct keys for attention to match. Motivated by Section~\ref{sec:hybrid},
we restrict attention in Qwen3.5-27B and compare the effect of an edit after
a toggle with its effect after a wait. In RWKV-7, we vary the lower bound on
the eigenvalues of each recurrent transition.

\begin{figure}[!htb]
\centering
\includegraphics[width=.65\linewidth]{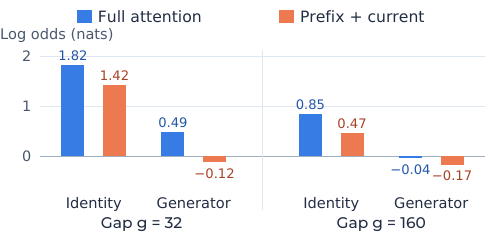}
\caption{\textbf{Qwen3.5-27B on \textsc{lamp}.} Mean correct-answer log odds
after a wait (identity) or a flip (generator), with full attention or attention
restricted to the shared prefix and current token.}
\label{fig:ic-window}
\end{figure}

\paragraph{Restricting attention.}
In the single-lamp task, we mask attention to earlier moves but retain access
to the task instructions, demonstrations, BOS token, and
current token. If we also mask the prompt prefix, the edit effect falls to
zero even after a wait.

At the intermediate delay ($g=32$), only Qwen3.5-27B retains a positive edit
effect through a flip. Restricting attention reverses the sign of the mean
effect after a flip and preserves most of the effect after a wait
(Figure~\ref{fig:ic-window}). The paired decrease in log odds is larger after
a flip at this delay (Table~\ref{tab:attn-paired}).

At the longest delay, even the unrestricted model shows little preference for
the correct answer after a flip. After a wait, the edit still affects the
readout under restricted attention. The delay exceeds the combined receptive
field of the short convolutions, so the recurrent fast weights can carry the edit to
the readout (Appendix~\ref{app:res:ic}).

\begin{figure}[!htb]
\centering
\includegraphics[width=.96\linewidth]{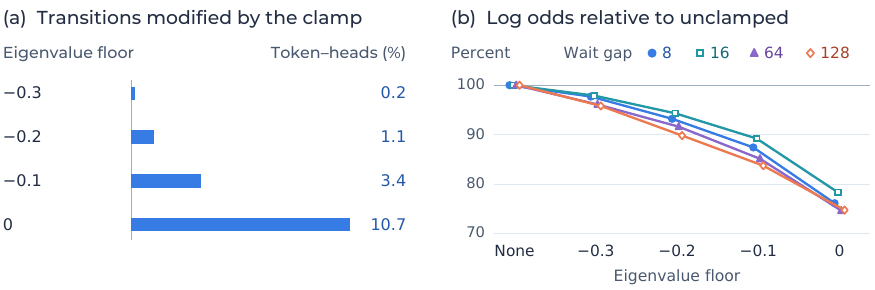}
\caption{\textbf{RWKV-7 spectral intervention.} (a) Percentage of token--head
transitions modified at each eigenvalue floor. (b) Mean edit log odds as a
percentage of the unclamped mean at each delay, with no move after the edit ($k=0$). Table~\ref{tab:rwkv-paired}
gives paired changes in nats.}
\label{fig:mech}
\end{figure}

\paragraph{Clamping negative eigenvalues in RWKV-7.}
We raise the eigenvalue floor to zero in steps (Figure~\ref{fig:mech}a).
At each floor, we scale the rank-one term only in transitions whose minimum
eigenvalue falls below it (Appendix~\ref{app:exp:real}). We compare each intervention with the unmodified model at
the same delay, using identical prompts, weights, and readout positions.

When only waits follow the edit, raising the floor progressively reduces
the mean edit effect at every delay (Figure~\ref{fig:mech}b). Even at a floor of zero, roughly three
quarters of the effect remains, so other recurrent dynamics also contribute
to retention. In a separate comparison with unmodified RWKV-7, the mean edit
effect falls close to zero or below after another toggle.

\section{Conclusion}
\label{sec:conclusion}

We bound how often a strictly stable gradient update can switch between
answers at a fixed readout margin on a repeated input. For bounded continuous stacks of such updates with convex losses and no
momentum, repeating any word eventually
fixes the encoded automaton state. Under the finite-state and coding assumptions
for hybrids, we trace each simple group divisor to an attention layer. At the
stability boundary, a recurrent update can itself sustain a toggle. Across
all four language models, we can detect an earlier edit after a delay when
the next command toggles a different bit. At the same delay, the mean edit
effect falls close to zero when the command toggles the edited bit.

\bibliographystyle{linkedplainnat}
\bibliography{refs}

\begin{thebibliography}{58}
\providecommand{\natexlab}[1]{#1}
\providecommand{\url}[1]{\texttt{#1}}
\expandafter\ifx\csname urlstyle\endcsname\relax
  \providecommand{\doi}[1]{doi: #1}\else
  \providecommand{\doi}{doi: \begingroup \urlstyle{rm}\Url}\fi

\bibitem[Alsmann et~al.(2026)Alsmann, Noori, and Lange]{alsmann2026temporal}
Eric Alsmann, Lowejatan Noori, and Martin Lange.
\newblock \href{https://proceedings.iclr.cc/paper_files/paper/2026/hash/8f8a0ef733de52edd0ba4a0dd83164e3-Abstract-Conference.html}{On the expressiveness of state space models via temporal logics}.
\newblock In \emph{International Conference on Learning Representations}, 2026.

\bibitem[Ba et~al.(2016)Ba, Hinton, Mnih, Leibo, and Ionescu]{ba2016using}
Jimmy Ba, Geoffrey~E. Hinton, Volodymyr Mnih, Joel~Z. Leibo, and Catalin Ionescu.
\newblock \href{https://proceedings.neurips.cc/paper_files/paper/2016/hash/9f44e956e3a2b7b5598c625fcc802c36-Abstract.html}{Using fast weights to attend to the recent past}.
\newblock In \emph{Advances in Neural Information Processing Systems}, volume~29, pages 4331--4339, 2016.

\bibitem[Barrington(1989)]{barrington1989bounded}
David~A. Barrington.
\newblock Bounded-width polynomial-size branching programs recognize exactly those languages in {NC}$^1$.
\newblock \emph{Journal of Computer and System Sciences}, 38\penalty0 (1):\penalty0 150--164, 1989.
\newblock \doi{10.1016/0022-0000(89)90037-8}.

\bibitem[Bauschke and Combettes(2017)]{bauschke2017convex}
Heinz~H. Bauschke and Patrick~L. Combettes.
\newblock \emph{Convex Analysis and Monotone Operator Theory in {H}ilbert Spaces}.
\newblock Springer, Cham, second edition, 2017.
\newblock \doi{10.1007/978-3-319-48311-5}.

\bibitem[Behrouz et~al.(2025)Behrouz, Zhong, and Mirrokni]{behrouz2025titans}
Ali Behrouz, Peilin Zhong, and Vahab Mirrokni.
\newblock Titans: Learning to memorize at test time.
\newblock In \emph{Advances in Neural Information Processing Systems}, volume~38, pages 125925--125962, 2025.
\newblock \doi{10.52202/085713-3786}.

\bibitem[Behrouz et~al.(2026{\natexlab{a}})Behrouz, Li, Kacham, Daliri, Deng, Zhong, Razaviyayn, and Mirrokni]{behrouz2025atlas}
Ali Behrouz, Zeman Li, Praneeth Kacham, Majid Daliri, Yuan Deng, Peilin Zhong, Meisam Razaviyayn, and Vahab Mirrokni.
\newblock \href{https://proceedings.mlr.press/v306/behrouz26b.html}{{ATLAS}: Learning to optimally memorize the context at test time}.
\newblock In \emph{Proceedings of the 43rd International Conference on Machine Learning}, volume 306 of \emph{Proceedings of Machine Learning Research}, pages 7361--7390, 2026{\natexlab{a}}.

\bibitem[Behrouz et~al.(2026{\natexlab{b}})Behrouz, Razaviyayn, Zhong, and Mirrokni]{behrouz2025miras}
Ali Behrouz, Meisam Razaviyayn, Peilin Zhong, and Vahab Mirrokni.
\newblock \href{https://proceedings.iclr.cc/paper_files/paper/2026/hash/d55f39791f04745b2e0c8abebf3dd5d7-Abstract-Conference.html}{It's all connected: A journey through test-time memorization, attentional bias, retention, and online optimization}.
\newblock In \emph{International Conference on Learning Representations}, 2026{\natexlab{b}}.

\bibitem[Brandoit et~al.(2026)Brandoit, Fyon, Braipson, Clara, {De Geeter}, Sacr{\'e}, Ernst, and Drion]{brandoit2026length}
Julien Brandoit, Arthur Fyon, Thomas Braipson, Tom Clara, Florent {De Geeter}, Pierre Sacr{\'e}, Damien Ernst, and Guillaume Drion.
\newblock Length-independent state tracking under a parallel scan.
\newblock \href{https://arxiv.org/abs/2609.32447}{arXiv:2609.32447}, 2026.

\bibitem[Cheng et~al.(2026)Cheng, Xu, Chen, Wang, Liu, Zhang, Jiang, and Lin]{cheng2026divide}
Ke~Cheng, Xin Xu, Yixiao Chen, Yuan Wang, Yue Liu, Jun Zhang, Jie Jiang, and Zhouchen Lin.
\newblock How do recurrent and attention layers divide labor in hybrid language models?
\newblock \href{https://arxiv.org/abs/2612.01267v2}{arXiv:2612.01267v2}, 2026.

\bibitem[Chung et~al.(2026)Chung, Choi, and Kim]{chung2026error}
Jiwan Chung, Heechan Choi, and Seon~Joo Kim.
\newblock \href{https://arxiv.org/abs/2605.07755}{Rethinking state tracking in recurrent models through error control dynamics}.
\newblock In \emph{Advances in Neural Information Processing Systems}, 2026.

\bibitem[Cohen et~al.(2021)Cohen, Kaur, Li, Kolter, and Talwalkar]{cohen2021gradient}
Jeremy Cohen, Simran Kaur, Yuanzhi Li, J.~Zico Kolter, and Ameet Talwalkar.
\newblock \href{https://openreview.net/pdf/49962b19307f5018fe57b60a80c6cecb9a29eb02.pdf}{Gradient descent on neural networks typically occurs at the edge of stability}.
\newblock In \emph{International Conference on Learning Representations}, 2021.

\bibitem[Combettes and Yamada(2015)]{combettes2015compositions}
Patrick~L. Combettes and Isao Yamada.
\newblock Compositions and convex combinations of averaged nonexpansive operators.
\newblock \emph{Journal of Mathematical Analysis and Applications}, 425\penalty0 (1):\penalty0 55--70, 2015.
\newblock \doi{10.1016/j.jmaa.2014.11.044}.

\bibitem[Damian et~al.(2023)Damian, Nichani, and Lee]{damian2023self}
Alex Damian, Eshaan Nichani, and Jason~D. Lee.
\newblock \href{https://openreview.net/pdf?id=nhKHA59gXz}{Self-stabilization: The implicit bias of gradient descent at the edge of stability}.
\newblock In \emph{International Conference on Learning Representations}, 2023.

\bibitem[Del{\'e}tang et~al.(2023)Del{\'e}tang, Ruoss, Grau-Moya, Genewein, Wenliang, Catt, Cundy, Hutter, Legg, Veness, and Ortega]{deletang2023neural}
Gr{\'e}goire Del{\'e}tang, Anian Ruoss, Jordi Grau-Moya, Tim Genewein, Li~Kevin Wenliang, Elliot Catt, Chris Cundy, Marcus Hutter, Shane Legg, Joel Veness, and Pedro~A. Ortega.
\newblock \href{https://openreview.net/pdf?id=WbxHAzkeQcn}{Neural networks and the {C}homsky hierarchy}.
\newblock In \emph{International Conference on Learning Representations}, 2023.

\bibitem[Grazzi et~al.(2025)Grazzi, Siems, Zela, Franke, Hutter, and Pontil]{grazzi2025unlocking}
Riccardo Grazzi, Julien Siems, Arber Zela, J{\"o}rg K.~H. Franke, Frank Hutter, and Massimiliano Pontil.
\newblock \href{https://proceedings.iclr.cc/paper_files/paper/2025/hash/5a0ce3abb720b740419e193c87afd080-Abstract-Conference.html}{Unlocking state-tracking in linear {RNN}s through negative eigenvalues}.
\newblock In \emph{International Conference on Learning Representations}, 2025.

\bibitem[Knorozova and Ronca(2024)]{knorozova2024cascades}
Nadezda~Alexandrovna Knorozova and Alessandro Ronca.
\newblock On the expressivity of recurrent neural cascades.
\newblock \emph{Proceedings of the AAAI Conference on Artificial Intelligence}, 38\penalty0 (9):\penalty0 10589--10596, 2024.
\newblock \doi{10.1609/aaai.v38i9.28929}.

\bibitem[Krohn and Rhodes(1965)]{krohn1965algebraic}
Kenneth Krohn and John Rhodes.
\newblock Algebraic theory of machines. {I}. {P}rime decomposition theorem for finite semigroups and machines.
\newblock \emph{Transactions of the American Mathematical Society}, 116:\penalty0 450--464, 1965.
\newblock \doi{10.1090/S0002-9947-1965-0188316-1}.

\bibitem[Li et~al.(2025)Li, Guo, and Andreas]{li2025trackstate}
Belinda~Z. Li, Zifan~Carl Guo, and Jacob Andreas.
\newblock \href{https://proceedings.mlr.press/v267/li25r.html}{({H}ow) do language models track state?}
\newblock In \emph{Proceedings of the 42nd International Conference on Machine Learning}, volume 267 of \emph{Proceedings of Machine Learning Research}, pages 34429--34452, 2025.

\bibitem[Li and Cotterell(2025)]{li2025characterizing}
Jiaoda Li and Ryan Cotterell.
\newblock Characterizing the expressivity of fixed-precision transformer language models.
\newblock In \emph{Advances in Neural Information Processing Systems}, volume~38, pages 177048--177092, 2025.
\newblock \doi{10.52202/085713-5329}.

\bibitem[Liu et~al.(2023{\natexlab{a}})Liu, Ash, Goel, Krishnamurthy, and Zhang]{liu2023flipflop}
Bingbin Liu, Jordan~T. Ash, Surbhi Goel, Akshay Krishnamurthy, and Cyril Zhang.
\newblock Exposing attention glitches with flip-flop language modeling.
\newblock In \emph{Advances in Neural Information Processing Systems}, volume~36, pages 25549--25583, 2023{\natexlab{a}}.
\newblock \doi{10.52202/075280-1112}.

\bibitem[Liu et~al.(2023{\natexlab{b}})Liu, Ash, Goel, Krishnamurthy, and Zhang]{liu2023transformers}
Bingbin Liu, Jordan~T. Ash, Surbhi Goel, Akshay Krishnamurthy, and Cyril Zhang.
\newblock \href{https://openreview.net/pdf/6fceba3e100352173ef8f64b4743424fc99f1e8d.pdf}{Transformers learn shortcuts to automata}.
\newblock In \emph{International Conference on Learning Representations}, 2023{\natexlab{b}}.

\bibitem[Liu et~al.(2025)Liu, Wang, Wu, Feng, Stone, and Liu]{liu2024longhorn}
Bo~Liu, Rui Wang, Lemeng Wu, Yihao Feng, Peter Stone, and Qiang Liu.
\newblock \href{https://proceedings.iclr.cc/paper_files/paper/2025/hash/ee0e45ff4de76cbfdf07015a7839f339-Abstract-Conference.html}{Longhorn: State space models are amortized online learners}.
\newblock In \emph{International Conference on Learning Representations}, 2025.

\bibitem[Liu et~al.(2026)Liu, Elflein, Litany, Gojcic, and Li]{liu2026binding}
Junchen Liu, Sven Elflein, Or~Litany, Zan Gojcic, and Ruilong Li.
\newblock \href{https://proceedings.mlr.press/v306/liu26ae.html}{Test-time training with {KV} binding is secretly linear attention}.
\newblock In \emph{Proceedings of the 43rd International Conference on Machine Learning}, volume 306 of \emph{Proceedings of Machine Learning Research}, pages 76116--76135, 2026.

\bibitem[Loo et~al.(2026)Loo, Tumma, Rusch, Lechner, Amini, and Rus]{loo2026parattt}
Noel Loo, Neehal Tumma, T.~Konstantin Rusch, Mathias Lechner, Alexander Amini, and Daniela Rus.
\newblock {ParaTTT}: Parallelizing test-time training layers with deep memories.
\newblock \href{https://arxiv.org/abs/2610.38255}{arXiv:2610.38255}, 2026.

\bibitem[Loshchilov and Hutter(2019)]{loshchilov2019adamw}
Ilya Loshchilov and Frank Hutter.
\newblock \href{https://openreview.net/pdf?id=Bkg6RiCqY7}{Decoupled weight decay regularization}.
\newblock In \emph{International Conference on Learning Representations}, 2019.

\bibitem[Maass and Orponen(1998)]{maass1998effect}
Wolfgang Maass and Pekka Orponen.
\newblock On the effect of analog noise in discrete-time analog computations.
\newblock \emph{Neural Computation}, 10\penalty0 (5):\penalty0 1071--1095, 1998.
\newblock \doi{10.1162/089976698300017359}.

\bibitem[Maass and Sontag(1999)]{maass1999analog}
Wolfgang Maass and Eduardo~D. Sontag.
\newblock Analog neural nets with {G}aussian or other common noise distributions cannot recognize arbitrary regular languages.
\newblock \emph{Neural Computation}, 11\penalty0 (3):\penalty0 771--782, 1999.
\newblock \doi{10.1162/089976699300016656}.

\bibitem[McNaughton and Papert(1971)]{mcnaughton1971counter}
Robert McNaughton and Seymour~A. Papert.
\newblock \href{https://mitpress.mit.edu/9780262130769/counter-free-automata/}{\emph{Counter-Free Automata}}.
\newblock The MIT Press, 1971.
\newblock ISBN 9780262130769.

\bibitem[Merity et~al.(2017)Merity, Xiong, Bradbury, and Socher]{merity2017pointer}
Stephen Merity, Caiming Xiong, James Bradbury, and Richard Socher.
\newblock \href{https://openreview.net/pdf?id=Byj72udxe}{Pointer sentinel mixture models}.
\newblock In \emph{International Conference on Learning Representations}, 2017.

\bibitem[Merrill and Sabharwal(2023)]{merrill2023parallelism}
William Merrill and Ashish Sabharwal.
\newblock The parallelism tradeoff: Limitations of log-precision transformers.
\newblock \emph{Transactions of the Association for Computational Linguistics}, 11:\penalty0 531--545, 2023.
\newblock \doi{10.1162/tacl_a_00562}.

\bibitem[Merrill et~al.(2024)Merrill, Petty, and Sabharwal]{merrill2024illusion}
William Merrill, Jackson Petty, and Ashish Sabharwal.
\newblock \href{https://proceedings.mlr.press/v235/merrill24a.html}{The illusion of state in state-space models}.
\newblock In \emph{Proceedings of the 41st International Conference on Machine Learning}, volume 235 of \emph{Proceedings of Machine Learning Research}, pages 35492--35506, 2024.

\bibitem[Mouseli and Moayedi(2026)]{mouseli2026computation}
Pedram Mouseli and Massieh Moayedi.
\newblock Computation, not memory: Chain-of-thought and state tracking in {LLM} agents.
\newblock \href{https://arxiv.org/abs/2610.25760v2}{arXiv:2610.25760v2}, 2026.

\bibitem[Nowak et~al.(2026)Nowak, Cotterell, and Boumasmoud]{nowak2026algebraic}
Franz Nowak, Ryan Cotterell, and Reda Boumasmoud.
\newblock \href{https://proceedings.mlr.press/v306/nowak26b.html}{An algebraic view of the expressivity of recurrent language models}.
\newblock In \emph{Proceedings of the 43rd International Conference on Machine Learning}, volume 306 of \emph{Proceedings of Machine Learning Research}, pages 94048--94075, 2026.

\bibitem[Peng et~al.(2025)Peng, Zhang, Goldstein, Alcaide, Du, Hou, Lin, Liu, Lu, Merrill, Song, Tan, Utpala, Wilce, Wind, Wu, Wuttke, and Zhou-Zheng]{peng2025rwkv7}
Bo~Peng, Ruichong Zhang, Daniel Goldstein, Eric Alcaide, Xingjian Du, Haowen Hou, Jiaju Lin, Jiaxing Liu, Janna Lu, William Merrill, Guangyu Song, Kaifeng Tan, Saiteja Utpala, Nathan Wilce, Johan~S. Wind, Tianyi Wu, Daniel Wuttke, and Christian Zhou-Zheng.
\newblock \href{https://proceedings.colm.cc/paper_files/paper/2025/hash/9246aa822579d9b29a140ecdac36ad60-Abstract-Conference.html}{{RWKV-7} ``{G}oose'' with expressive dynamic state evolution}.
\newblock In \emph{Conference on Language Modeling}, 2025.

\bibitem[Petty et~al.(2026)Petty, Merrill, and Sabharwal]{petty2026statebench}
Jackson Petty, William Merrill, and Ashish Sabharwal.
\newblock A fine-grained hierarchy and benchmark for state tracking in language models.
\newblock \href{https://arxiv.org/abs/2611.03094}{arXiv:2611.03094}, 2026.

\bibitem[Polyak(1964)]{polyak1964some}
Boris~T. Polyak.
\newblock Some methods of speeding up the convergence of iteration methods.
\newblock \emph{USSR Computational Mathematics and Mathematical Physics}, 4\penalty0 (5):\penalty0 1--17, 1964.
\newblock \doi{10.1016/0041-5553(64)90137-5}.

\bibitem[{Qwen Team}(2026)]{qwen2026qwen35}
{Qwen Team}.
\newblock {Qwen3.5-9B-Base} and {Qwen3.5-27B}.
\newblock Hugging Face model cards for \href{https://huggingface.co/Qwen/Qwen3.5-9B-Base}{9B-Base} and \href{https://huggingface.co/Qwen/Qwen3.5-27B}{27B}, 2026.

\bibitem[{Qwen Team} and {Hugging Face}(2026)]{hf2026qwen3next}
{Qwen Team} and {Hugging Face}.
\newblock {Qwen3-Next} gated delta rule implementation.
\newblock \href{https://github.com/huggingface/transformers/blob/v5.24.0/src/transformers/models/qwen3_next/modeling_qwen3_next.py}{Hugging Face Transformers, v5.24.0}, 2026.

\bibitem[{RWKV}(2026)]{rwkv2026g1l}
{RWKV}.
\newblock {RWKV7-G1l-7.2B-20261031}.
\newblock \href{https://huggingface.co/RWKV/RWKV7-G1l-7.2B-20261031}{Hugging Face model card}, 2026.

\bibitem[Santoni(2026)]{santoni2026yggdrasil}
Cosmo Santoni.
\newblock {Yggdrasil}: Tree-routed recurrent experts for state tracking and fast {CPU} inference.
\newblock \href{https://arxiv.org/abs/2611.29954}{arXiv:2611.29954}, 2026.

\bibitem[Sarrof et~al.(2024)Sarrof, Veitsman, and Hahn]{sarrof2024expressive}
Yash Sarrof, Yana Veitsman, and Michael Hahn.
\newblock The expressive capacity of state space models: A formal language perspective.
\newblock In \emph{Advances in Neural Information Processing Systems}, volume~37, pages 41202--41241, 2024.
\newblock \doi{10.52202/079017-1304}.

\bibitem[Schlag et~al.(2021)Schlag, Irie, and Schmidhuber]{schlag2021linear}
Imanol Schlag, Kazuki Irie, and J{\"u}rgen Schmidhuber.
\newblock \href{https://proceedings.mlr.press/v139/schlag21a.html}{Linear transformers are secretly fast weight programmers}.
\newblock In \emph{Proceedings of the 38th International Conference on Machine Learning}, volume 139 of \emph{Proceedings of Machine Learning Research}, pages 9355--9366, 2021.

\bibitem[Schmidhuber(1992)]{schmidhuber1992learning}
J{\"u}rgen Schmidhuber.
\newblock Learning to control fast-weight memories: An alternative to dynamic recurrent networks.
\newblock \emph{Neural Computation}, 4\penalty0 (1):\penalty0 131--139, 1992.
\newblock \doi{10.1162/neco.1992.4.1.131}.

\bibitem[Sch{\"u}tzenberger(1965)]{schutzenberger1965finite}
Marcel-Paul Sch{\"u}tzenberger.
\newblock On finite monoids having only trivial subgroups.
\newblock \emph{Information and Control}, 8\penalty0 (2):\penalty0 190--194, 1965.
\newblock \doi{10.1016/S0019-9958(65)90108-7}.

\bibitem[Shikder et~al.(2026)Shikder, Dey, Min{\'a}{\v{c}}, and Muller]{shikder2026symmetry}
Anif~N. Shikder, Ramit Dey, J{\'a}n Min{\'a}{\v{c}}, and Lyle~E. Muller.
\newblock Symmetry in time: A representation theory of linear recurrent memory.
\newblock \href{https://arxiv.org/abs/2611.17162}{arXiv:2611.17162}, 2026.

\bibitem[Siems et~al.(2025)Siems, Carstensen, Zela, Hutter, Pontil, and Grazzi]{siems2025deltaproduct}
Julien Siems, Timur Carstensen, Arber Zela, Frank Hutter, Massimiliano Pontil, and Riccardo Grazzi.
\newblock {DeltaProduct}: Improving state-tracking in linear {RNN}s via {H}ouseholder products.
\newblock In \emph{Advances in Neural Information Processing Systems}, volume~38, pages 170628--170672, 2025.
\newblock \doi{10.52202/085713-5141}.

\bibitem[Straubing(1994)]{straubing1994finite}
Howard Straubing.
\newblock \emph{Finite Automata, Formal Logic, and Circuit Complexity}.
\newblock Birkh{\"a}user, Boston, MA, 1994.
\newblock \doi{10.1007/978-1-4612-0289-9}.

\bibitem[Sun et~al.(2025)Sun, Li, Dalal, Xu, Vikram, Zhang, Dubois, Chen, Wang, Koyejo, Hashimoto, and Guestrin]{sun2024learning}
Yu~Sun, Xinhao Li, Karan Dalal, Jiarui Xu, Arjun Vikram, Genghan Zhang, Yann Dubois, Xinlei Chen, Xiaolong Wang, Sanmi Koyejo, Tatsunori Hashimoto, and Carlos Guestrin.
\newblock \href{https://proceedings.mlr.press/v267/sun25h.html}{Learning to ({L}earn at test time): {RNN}s with expressive hidden states}.
\newblock In \emph{Proceedings of the 42nd International Conference on Machine Learning}, volume 267 of \emph{Proceedings of Machine Learning Research}, pages 57503--57522, 2025.

\bibitem[von Oswald et~al.(2026)von Oswald, Scherrer, Kobayashi, Versari, Yang, Schlegel, Maile, Schimpf, Sieberling, Meulemans, Saurous, Lajoie, Frenkel, Pascanu, {Ag{\"u}era y Arcas}, and Sacramento]{vonoswald2025mesanet}
Johannes von Oswald, Nino Scherrer, Seijin Kobayashi, Luca Versari, Songlin Yang, Maximilian Schlegel, Kaitlin Maile, Yanick Schimpf, Oliver Sieberling, Alexander Meulemans, Rif~A. Saurous, Guillaume Lajoie, Charlotte Frenkel, Razvan Pascanu, Blaise {Ag{\"u}era y Arcas}, and Jo{\~a}o Sacramento.
\newblock \href{https://proceedings.iclr.cc/paper_files/paper/2026/file/2c3d5a4eff20d24390a445762d61bfbb-Paper-Conference.pdf}{{MesaNet}: Sequence modeling by locally optimal test-time training}.
\newblock In \emph{International Conference on Learning Representations}, 2026.

\bibitem[Wang et~al.(2026)Wang, Shi, and Fox]{wang2025testtime}
Ke~Alexander Wang, Jiaxin Shi, and Emily~B. Fox.
\newblock \href{https://www.jmlr.org/papers/v27/25-0903.html}{Test-time regression: a unifying framework for designing sequence models with associative memory}.
\newblock \emph{Journal of Machine Learning Research}, 27\penalty0 (169):\penalty0 1--41, 2026.

\bibitem[Weiss et~al.(2018)Weiss, Goldberg, and Yahav]{weiss2018practical}
Gail Weiss, Yoav Goldberg, and Eran Yahav.
\newblock On the practical computational power of finite precision {RNN}s for language recognition.
\newblock In \emph{Proceedings of the 56th Annual Meeting of the Association for Computational Linguistics (Volume 2: Short Papers)}, pages 740--745, 2018.
\newblock \doi{10.18653/v1/P18-2117}.

\bibitem[Widrow and Hoff(1960)]{widrow1960adaptive}
Bernard Widrow and Marcian~E. Hoff, Jr.
\newblock \href{https://isl.stanford.edu/~widrow/papers/c1960adaptiveswitching.pdf}{Adaptive switching circuits}.
\newblock In \emph{1960 IRE WESCON Convention Record, Part 4}, pages 96--104, 1960.

\bibitem[Yang et~al.(2024{\natexlab{a}})Yang, Chiang, and Angluin]{yang2024masked}
Andy Yang, David Chiang, and Dana Angluin.
\newblock Masked hard-attention transformers recognize exactly the star-free languages.
\newblock In \emph{Advances in Neural Information Processing Systems}, volume~37, pages 10202--10235, 2024{\natexlab{a}}.
\newblock \doi{10.52202/079017-0327}.

\bibitem[Yang and Zhang(2024)]{yang2024fla}
Songlin Yang and Yu~Zhang.
\newblock {FLA}: A {T}riton-based library for hardware-efficient implementations of linear attention mechanism.
\newblock \href{https://github.com/fla-org/flash-linear-attention}{Software repository}, 2024.

\bibitem[Yang et~al.(2024{\natexlab{b}})Yang, Wang, Shen, Panda, and Kim]{yang2024gla}
Songlin Yang, Bailin Wang, Yikang Shen, Rameswar Panda, and Yoon Kim.
\newblock \href{https://proceedings.mlr.press/v235/yang24ab.html}{Gated linear attention transformers with hardware-efficient training}.
\newblock In \emph{Proceedings of the 41st International Conference on Machine Learning}, volume 235 of \emph{Proceedings of Machine Learning Research}, pages 56501--56523, 2024{\natexlab{b}}.

\bibitem[Yang et~al.(2025)Yang, Kautz, and Hatamizadeh]{yang2025gated}
Songlin Yang, Jan Kautz, and Ali Hatamizadeh.
\newblock \href{https://proceedings.iclr.cc/paper_files/paper/2025/hash/4904fad153f6434a7bcf04465d4be2cc-Abstract-Conference.html}{Gated delta networks: Improving {Mamba2} with delta rule}.
\newblock In \emph{International Conference on Learning Representations}, 2025.

\bibitem[Zhang et~al.(2026)Zhang, Bi, Hong, Zhang, Luan, Yang, Sunkavalli, Freeman, and Tan]{zhang2025lact}
Tianyuan Zhang, Sai Bi, Yicong Hong, Kai Zhang, Fujun Luan, Songlin Yang, Kalyan Sunkavalli, William~T. Freeman, and Hao Tan.
\newblock \href{https://proceedings.iclr.cc/paper_files/paper/2026/hash/ffbfff81fb78e4bb558273b91e12e318-Abstract-Conference.html}{Test-time training done right}.
\newblock In \emph{International Conference on Learning Representations}, 2026.

\bibitem[Zhang et~al.(2025)Zhang, Lin, Yao, Hu, Meng, Liu, Men, Yang, Li, Li, Lu, Liu, Chen, Xu, Yu, Wang, Fan, Zhong, Yuan, Zhang, Zhang, Liu, Wang, Fang, He, Liu, Li, Su, Qiu, Pang, Yan, Jiang, Huang, Yin, You, Wei, Wang, Hong, Chen, Chen, Wang, Zheng, Wang, Liu, Dong, Zhang, Pan, Wu, Wu, Guan, Tao, Fu, Xu, Wang, Lai, Wu, Zhou, Yang, and Du]{kimi2025linear}
Yu~Zhang, Zongyu Lin, Xingcheng Yao, Jiaxi Hu, Fanqing Meng, Chengyin Liu, Xin Men, Songlin Yang, Zhiyuan Li, Wentao Li, Enzhe Lu, Weizhou Liu, Yanru Chen, Weixin Xu, Longhui Yu, Yejie Wang, Yu~Fan, Longguang Zhong, Enming Yuan, Dehao Zhang, Yizhi Zhang, T.~Y. Liu, Haiming Wang, Shengjun Fang, Weiran He, Shaowei Liu, Yiwei Li, Jianlin Su, Jiezhong Qiu, Bo~Pang, Junjie Yan, Zhejun Jiang, Weixiao Huang, Bohong Yin, Jiacheng You, Chu Wei, Zhengtao Wang, Chao Hong, Yutian Chen, Guanduo Chen, Yucheng Wang, Huabin Zheng, Feng Wang, Yibo Liu, Mengnan Dong, Zheng Zhang, Siyuan Pan, Wenhao Wu, Yuhao Wu, Longyu Guan, Jiawen Tao, Guohong Fu, Xinran Xu, Yuzhi Wang, Guokun Lai, Yuxin Wu, Xinyu Zhou, Zhilin Yang, and Yulun Du.
\newblock {Kimi Linear}: An expressive, efficient attention architecture.
\newblock \href{https://arxiv.org/abs/2510.26692}{arXiv:2510.26692}, 2025.
\newblock \href{https://huggingface.co/moonshotai/Kimi-Linear-48B-A3B-Base}{48B-A3B-Base model card}.

\end{thebibliography}

\clearpage
\appendix
\section*{\fontsize{13}{16}\selectfont Appendix}
\section{Gate placement and repeated inputs}
\label{app:remarks}

\begin{remark}[Gate and effective-step bounds under coupled and decoupled decay]
\label{rem:placement}
For a normalized key $\hat k$, evaluating the delta-rule gradient after decay gives
$S'=\alpha S(I-\beta\hat k\hat k^\top)+\beta v\hat k^\top$.
The eigenvalue along the key is $\alpha(1-\beta)$, as in Example~\ref{ex:gdn}.
If we apply decay separately, the update becomes $S'=\alpha S-\beta(S\hat k-v)\hat k^\top$,
with eigenvalue $\alpha-\beta$ along the key. In both cases, the effective step
along the key equals one minus this eigenvalue. For $0<\beta\le1$, the coupled
update has a nonnegative eigenvalue along the key. Under decoupled decay, the
corresponding eigenvalue approaches $-1$ as $\alpha\to0$ and $\beta\to1$.
The coupled gradient term is $\alpha\beta(S\hat k-v/\alpha)\hat k^\top$, so
$\eta L=\alpha\beta$ under coupled decay and $\eta L=\beta$ under decoupled decay.
With zero momentum, Definition~\ref{def:beff} gives effective step sizes
$1-\alpha+\alpha\beta$ and $1-\alpha+\beta$, respectively.
\end{remark}

\begin{remark}[Momentum and quadratic stability]
\label{rem:regime-main}
For a scalar quadratic of curvature $\lambda>0$, the recursion with both gates
has characteristic polynomial $z^2-(\alpha+\mu-\eta\lambda)z+\alpha\mu$.
For $0<\alpha\le1$, $0\le\mu<1$, and $\eta>0$, both roots lie in the open unit
disk exactly when $\eta\lambda<(1+\alpha)(1+\mu)$. For $\mu=0$, this condition
reduces to $\beff<2$. For $\alpha=1$ and $\mu>0$, asymptotic stability holds
for $\eta\lambda<2(1+\mu)$, while the sufficient descent condition requires
$\eta\lambda<2(1-\mu)$.
\end{remark}

\begin{remark}[Fixed objectives on repeated letters]
\label{rem:single}
Different tokens can induce different objectives. On the word $(ab)^n$, for
example, unit gradient steps on $(v-1)^2/2$ and $(v+1)^2/2$ alternate between
$1$ and $-1$. Each complete copy of $ab$ sends every initial state to $-1$.
Lemma~\ref{lem:budget} applies when the update operator stays fixed throughout
the run. To apply it in Corollary~\ref{cor:nogroup}, we repeat one letter that
represents a nonidentity element. Every generating alphabet for a nontrivial
group contains such a letter.
\end{remark}

\begin{corollary}[Attenuation near the stability boundary under a capped gate]
\label{cor:tradeoff}
Consider a fixed key under decoupled decay with $\beta\le1$, and let
$\gamma=2-\beff=1+\alpha-\beta$. If $\beff\ge2-\delta$, then
$\alpha\le\gamma\le\delta$. Suppose $0<\gamma<1$ and the initial displacement
from the affine fixed point has magnitude $A>\varepsilon$ along the key.
The magnitude remains at least $\varepsilon$ through write
\begin{equation}
 L_{\max}=\left\lfloor\frac{\log(A/\varepsilon)}
                          {-\log(1-\gamma)}\right\rfloor .
 \label{eq:tradeoff}
\end{equation}
\end{corollary}

\begin{proof}
The eigenvalue along the key is $\alpha-\beta=-(1-\gamma)$, so the
displacement has magnitude $A(1-\gamma)^t$ after $t$ writes. Each write also
multiplies the orthogonal components of any state difference by $\alpha$.
At the gate limit $\beta=1$, we have $\gamma=\alpha$. In
Section~\ref{sec:exp:placement}, we compare fixed and input-dependent decay
over a range of stability margins.
\end{proof}

\section{Stable writes, switching bounds, and finite-state codes}
\label{app:budget}

Throughout this section, we assume that $\ell$ is differentiable,
$L$-smooth, and bounded below, and we write $g_t=\nabla\ell(W_t)$.

\subsection{Reduction to gradient descent and heavy-ball updates}

\begin{lemma}[Decay is $L_2$ regularization]
\label{lem:decay}
For $\alpha\in(0,1]$ and $\eta>0$, define
$\tilde\ell(W) := \ell(W) + \frac{1-\alpha}{2\eta}\norm{W}^2$. Then
\begin{equation}
  \alpha W - \eta\nabla\ell(W) \;=\; W - \eta\nabla\tilde\ell(W).
\end{equation}
The regularized loss $\tilde\ell$ is $\tilde L$-smooth with
$\tilde L \le L + \frac{1-\alpha}{\eta}$. It is bounded below whenever $\ell$ is bounded below and convex whenever
$\ell$ is convex.
In particular, $\eta\tilde L \le \eta L + (1-\alpha) = (1-\mu)\beff$.
\end{lemma}

\begin{proof}
Differentiating the regularized loss gives $\nabla\ell(W)+(1-\alpha)W/\eta$,
with Lipschitz constant at most $L+(1-\alpha)/\eta$. The added quadratic
is nonnegative and convex.
\end{proof}

\begin{lemma}[Heavy-ball Lyapunov function]
\label{lem:hb}
Let $\alpha=1$ and $\mu\in[0,1)$. Define the increment
$d_t := W_{t+1}-W_t = \mu d_{t-1}-\eta g_t$ and the energy
$E_t := \ell(W_t) + \frac{\mu}{2\eta}\norm{d_{t-1}}^2$. Then
\begin{equation}
  E_{t+1} \;\le\; E_t - \Big(\frac{1-\mu}{\eta}-\frac{L}{2}\Big)\norm{d_t}^2 ,
\end{equation}
so $\beff=\eta L/(1-\mu)\le2-\delta$ gives a descent coefficient of at least
$(1-\mu)\delta/(2\eta)$.
\end{lemma}

\begin{proof}
By $L$-smoothness,
$\ell(W_{t+1}) \le \ell(W_t) + \inner{g_t}{d_t} + \frac{L}{2}\norm{d_t}^2$.
Substituting $g_t = (\mu d_{t-1}-d_t)/\eta$ from the update rule gives
\begin{align}
  \inner{g_t}{d_t}
  &= \frac{\mu}{\eta}\inner{d_{t-1}}{d_t} - \frac{1}{\eta}\norm{d_t}^2 \notag\\
  &\le \frac{\mu}{2\eta}\big(\norm{d_{t-1}}^2+\norm{d_t}^2\big) - \frac{1}{\eta}\norm{d_t}^2 .
\end{align}
We substitute this bound into the smoothness inequality and collect
$\frac{\mu}{2\eta}\norm{d_t}^2$ in $E_{t+1}$.
\end{proof}

\subsection{Proof of Lemma~\ref{lem:budget}}
\label{app:budget-proof}

\begin{proof}
Fix $x$ and write $\eta=\eta(x)$, $\alpha=\alpha(x)$, $\nu=\alpha\mu$, and
$F(W)=\ell_x(W)+(1-\alpha)(1-\mu)\norm{W}^2/(2\eta)$.
Let $\Delta_t=W_{t+1}-W_t$. To account for a buffer $M_0$ inherited from a
different input, set $\Delta_{-1}=(M_0-(1-\alpha)W_0)/\alpha$.
Substituting into Definition~\ref{def:ttt}, we obtain, for all $t\ge0$,
\[
 \Delta_t=\nu\Delta_{t-1}-\eta\nabla F(W_t).
\]
Set $L_F=L_x+(1-\alpha)(1-\mu)/\eta$ and
$E_t=F(W_t)+\nu\norm{\Delta_{t-1}}^2/(2\eta)$.
We apply Lemma~\ref{lem:hb} with objective $F$ and momentum $\nu$ to obtain
$\eta(E_{t+1}-E_t)\le-a\norm{\Delta_t}^2$, where $a=1-\nu-\eta L_F/2$ satisfies
\[
 2a=(1-\mu)(2-\beff)+3\mu(1-\alpha)\ge(1-\mu)\delta .
\]
Let $B_x=\sup_{\rm entry}(E_0-\inf F)$, where the supremum runs over reachable
entry states. For fixed $x$, this supremum is finite because $\alpha>0$ and the
bounds on the weights also bound $M_t=W_t-\alpha(x_t)W_{t-1}$. Summing the
energy decreases bounds the sum of squared increments by $\eta B_x/a\le K_x$.
For $L_x>0$, we use $\eta L_x\le (1-\mu)(2-\delta)$ to obtain
$K_x\le4B_x/(L_x\delta)$.
\end{proof}

\subsection{Proof of Theorem~\ref{thm:switch}}

\begin{proof}
The first $w_0$ positions contribute at most $w_0$ switches. By
Assumption~\ref{ass:local}, all subsequent readouts use the same input
$x_\sigma$. Since distinct output regions lie at least $D_o$ apart, each
switch requires $\norm{W_{t+1}-W_t}\ge D_o/\Lambda$ when $\Lambda>0$.
We sum the squared increments at these switches and apply Lemma~\ref{lem:budget}.
For $\Lambda=0$, the readout at a fixed input is constant.
\end{proof}

\begin{proof}[Proof of Corollary~\ref{cor:nogroup}]
On $1^n$, both parity and a counter that reports its residue modulo $m\ge2$
change label at every step. For a nontrivial finite group, choose a letter
$\sigma$ that represents a nonidentity element of order $p\ge2$. On successive
prefixes of $\sigma^n$, the identity test accepts exactly at multiples of $p$.
At each positive multiple, the preceding prefix gives a rejection. The resulting
$\lfloor n/p\rfloor$ or more switches contradict the length-independent bound
in Theorem~\ref{thm:switch} for sufficiently large $n$, as in the two counting tasks.
\end{proof}

\subsection{Proofs of Lemmas~\ref{lem:avg} and \ref{lem:perm}}
We use the following characterization of averaged maps. For $0<\kappa<1$ and
$R=\mathrm{Id}-T$, the map $T$ is $\kappa$-averaged exactly when, for all $W,W'$,
\begin{equation}
 \norm{TW-TW'}^2\le\norm{W-W'}^2-
       \tfrac{1-\kappa}{\kappa}\norm{RW-RW'}^2 .
 \label{eq:avg}
\end{equation}
\begin{proof}[Proof of Lemma~\ref{lem:avg}]
By Lemma~\ref{lem:decay}, we may write $T=\mathrm{Id}-\eta\nabla\tilde\ell$
with $\tilde\ell$ convex. If $\beff(x)=0$, then $\alpha=1$ and the gradient of
the loss is constant. Since the loss is bounded below, that gradient vanishes.
The identity map is $\kappa$-averaged for every $\kappa\in(0,1)$. Otherwise,
take $\tilde L=L+(1-\alpha)/\eta$, so $\eta\tilde L=\beff$.
By the Baillon--Haddad theorem \citep{bauschke2017convex}, the gradient
$\nabla\tilde\ell$ is $\tilde L^{-1}$-cocoercive. Thus
$\inner{\nabla\tilde\ell(W)-\nabla\tilde\ell(W')}{W-W'}\ge \tilde L^{-1}\norm{\nabla\tilde\ell(W)-\nabla\tilde\ell(W')}^2$.
With $\Delta=\nabla\tilde\ell(W)-\nabla\tilde\ell(W')$ and $u=W-W'$, we obtain
\begin{align}
  \norm{TW-TW'}^2 &= \norm{u}^2 - 2\eta\inner{\Delta}{u} + \eta^2\norm{\Delta}^2 \notag \\
  &\le \norm{u}^2 - \eta\Big(\frac{2}{\tilde L}-\eta\Big)\norm{\Delta}^2
   = \norm{u}^2 - \frac{2-\beff}{\beff}\,\eta^2\norm{\Delta}^2 ,
\end{align}
which is \eqref{eq:avg} with $\kappa=\beff/2$ since
$(\mathrm{Id}-T)W-(\mathrm{Id}-T)W'=\eta\Delta$.

For two initial points, let $d_0,d_1,d_2$ denote the differences between their
states before either write, after $T_1$, and after $T_2$, respectively. Set
$c_i=(1-\kappa_i)/\kappa_i$. We apply \eqref{eq:avg} twice and use the weighted
Cauchy--Schwarz inequality to obtain
\[
 \norm{d_0}^2-\norm{d_2}^2
 \ge \sum_{i=1}^2 c_i\norm{d_{i-1}-d_i}^2
 \ge (c_1^{-1}+c_2^{-1})^{-1}\norm{d_0-d_2}^2 .
\]
We thus recover the composition formula of \citet{combettes2015compositions},
with averaging parameter $\kappa$ satisfying
\begin{equation}
 \frac{\kappa}{1-\kappa}=
 \frac{\kappa_1}{1-\kappa_1}+\frac{\kappa_2}{1-\kappa_2}.
 \label{eq:additive}
\end{equation}
For $0<\delta<2$, we iterate this formula with parameter $1-\delta/2$ for
each of the $k$ maps. The parameter $\kappa_k$ of their composition satisfies
$1-\kappa_k=\delta/[k(2-\delta)+\delta]$.
\end{proof}

\begin{proof}[Proof of Lemma~\ref{lem:perm} and its bounded-set extension]
We show that an averaged map $T$ fixes every point in any nonempty bounded
set $K$ with $T(K)=K$. Taking $K=S$ gives the lemma. Since $T$ maps $K$ onto
itself, we can choose a two-sided orbit in $K$ through any $z_0\in K$. Let
$d_j=z_{j+1}-z_j$. Applying \eqref{eq:avg} to consecutive states gives
\begin{equation}
 \norm{d_{j+1}}^2+\frac{1-\kappa}{\kappa}\norm{d_{j+1}-d_j}^2
 \le \norm{d_j}^2 .
 \label{eq:increments}
\end{equation}
Summing from $-N$ to $-1$ bounds the sum of squared differences between
successive increments uniformly in $N$. Hence $d_{j+1}-d_j\to0$ as
$j\to-\infty$. For each fixed $m$, summing $m$ consecutive increments gives
$z_{j+m}-z_j=m d_j+o(1)$ in this limit. The left side has norm at most
$\diam(K)$, and $\norm{d_0}\le\norm{d_j}$ for $j<0$. We conclude that
$\norm{d_0}\le\diam(K)/m$ for every $m$, so $Tz_0=z_0$.
\end{proof}

\subsection{Proof of Theorem~\ref{thm:starfree}}
\label{app:star-proof}

\begin{proof}[Proof of Theorem~\ref{thm:starfree}]
Fix an input prefix and a nonempty word $w$. Let $z_n$ denote the joint state
after the prefix and $n$ copies of $w$, and let $\Phi$ denote the transition
induced by $w$. The set $K$ of accumulation points of this bounded orbit is
nonempty and compact because the state space is finite-dimensional. On the
closure of the reachable states, $\Phi$ acts by the same cascade of continuous
maps. Continuity gives $\Phi(K)\subseteq K$. To see the reverse inclusion,
take any $z_{n_j}\to z\in K$ with $n_j\to\infty$. A convergent subsequence of
$z_{n_j-1}$ has a limit in $K$ that $\Phi$ maps to $z$.

We prove by induction over the layers that $\Phi$ fixes every coordinate of
every point in $K$. Suppose it fixes the coordinates below layer $i$ at word
boundaries. For a tuple $p$ of these coordinates that occurs in $K$, let
$K_i(p)$ consist of the possible states of layer $i$ above $p$. We use the
empty tuple for the bottom layer. During one copy of $w$, the pair $(p,w)$
determines the entire trajectory of the lower layers and hence every input to
layer $i$. The resulting word map $T_{w,p}$ is a fixed composition of averaged
maps. It maps $K_i(p)$ onto itself because every joint state in $K$ has a
preimage in $K$, and the induction hypothesis gives that preimage the same
lower tuple $p$. By the bounded-set extension of Lemma~\ref{lem:perm},
$T_{w,p}$ fixes every point of the fiber. Token-wise maps carry no state
between positions.

It follows that $\norm{z_{n+1}-z_n}\to0$. Otherwise we could choose a
subsequence with displacement bounded away from zero. This subsequence has a
further subsequence converging to a point of $K$, where continuity of $\Phi$
and the fixed-point property force the displacement to vanish. If $w$ induced
a nontrivial cycle in $A$, we could choose a prefix reaching that cycle.
The joint states at successive word boundaries would then be at least
$D_{\min}-2\varepsilon$ apart. This contradiction proves aperiodicity.
The theorem of Sch\"utzenberger gives star-freeness
\citep{schutzenberger1965finite}. For an exact joint code, the finite reachable
set is closed and all self-maps on it are continuous. For a single layer driven
by input letters, continuity in the state follows from nonexpansiveness.
\end{proof}

The same argument applies to a continuous hybrid if every finite attention
monoid is aperiodic. Equip the finite attention state sets with the discrete
topology. The controlled word map at an attention layer belongs to the layer
monoid and maps the finite fiber onto itself. On that fiber the map is a
permutation, which must be the identity by aperiodicity. This gives the
induction step for attention layers as well.

\noindent\textbf{Recognition with a fixed readout margin.}
For recognition of a regular language by a pure TTT stack, we can replace the
state prototypes by a readout margin. Suppose that, for each input letter, the
output depends continuously on the incoming joint state throughout the
reachable closure. Assume that the two decision regions are at least $D_o>0$
apart at all lengths. If $w$ induced a cycle of length $m>1$ in the minimal
automaton, minimality would give a suffix $v$ distinguishing consecutive states
$q$ and $qw$ on the cycle. If the suffix is empty, we can use $w^m$, which fixes
both states. Starting from a prefix that reaches $q$, let $z_j$ denote the joint
state after $j$ further copies of $w$. Whenever $j$ is a multiple of $m$, the
suffix $v$ gives different decisions from $z_j$ and $z_{j+1}$. Yet the orbit
argument gives $\norm{z_{j+1}-z_j}\to0$. The output map for the fixed nonempty
suffix $v$ is uniformly continuous on the compact reachable closure, so the
two outputs must approach one another. This contradicts the fixed margin.
Thus the transition monoid of the minimal automaton is aperiodic.

\subsection{Proof of Theorem~\ref{thm:hybrid} and Corollary~\ref{cor:hybrid}}
\label{app:hybrid}

\begin{proof}[Exact joint coding]
Let $C=c(Q)$ be the set of reachable joint states and $P_i$ its finite projection
onto layer $i$. We use the input letter and the tuple of lower states
\emph{before} the update as the local control $\lambda=(\sigma,p_{<i})$.
Since information flows from lower to higher layers at each position, this
control also determines all lower outputs during the update.
For a TTT layer, define the compatible local states by
\[
 D_\lambda=\{s\in P_i:\text{ some }z\in C
                 \text{ has } z_{<i}=p_{<i}\text{ and }z_i=s\}.
\]
The same averaged map $T_\lambda$ sends every compatible state
$s\in D_\lambda$ to its successor $T_\lambda s\in P_i$, independently of the
higher states. To define a map on the entire local state set, we adjoin a sink
$\bot$ to $P_i$. Each control sends incompatible states to $\bot$ and fixes
$\bot$. The resulting total maps generate a finite transformation monoid $H_i$.

Suppose a word in the completed generators had a cycle of length greater than
one. No intermediate state on the cycle could visit the absorbing state $\bot$.
The word therefore acts on this cycle by a composition of the original averaged
maps. By Lemmas~\ref{lem:avg} and~\ref{lem:perm}, this composition fixes each
point of the cycle, a contradiction. Thus every element of $H_i$ has only
cycles of length one, so $H_i$ is aperiodic. For an attention layer, we keep its
full finite state set. Each compatible lower control selects a transformation
in $M_j$, and for an unreachable lower tuple we may select the identity.
Token-wise maps require no additional state.

For each input letter, these choices define a transformation of the finite
product of local state sets. Each component uses only that letter and the
tuple of lower states. Such transformations belong to the transformation
wreath product of the component monoids in cascade order
\citep{krohn1965algebraic,straubing1994finite}. They generate a submonoid
that preserves the reachable set $C$. We restrict its action to $C$ and
identify $c(q)$ with $q$ to obtain a surjective homomorphism onto $M(A)$.
Thus $M(A)$ divides the wreath product. Finite aperiodic monoids are closed
under division and wreath products, and a simple group that divides a finite
wreath product divides at least one factor
\citep{krohn1965algebraic,straubing1994finite}. Every nontrivial simple
group divisor of $M(A)$ must therefore divide an attention monoid. If all
attention monoids are aperiodic, then $M(A)$ is aperiodic and the language
is star-free by the theorem of Sch\"utzenberger \citep{schutzenberger1965finite}.
\end{proof}

\noindent\textbf{Invariant cells at finite interfaces.}
We next give sufficient conditions for the same conclusion under approximate
coding. For each TTT layer $i$, take a finite family of nonempty bounded
cells $C_{i,s}$ with positive pairwise separation. For attention layers,
use the actual finite states as labels. On reachable tuples of labels,
assume the following properties.
\begin{enumerate}
 \item For each input letter and tuple of lower labels, every compatible local
 label has a unique successor label, and every run follows the prescribed
 transition. At attention layer $j$, a single element of $M_j$ implements all
 these transitions for the given control.
 \item For each such control $\lambda$ at a TTT layer, one averaged map
 $T_\lambda$ satisfies $T_\lambda(C_{i,s})\subseteq C_{i,s'}$ for
 \emph{every} compatible transition $s\mapsto s'$. For example, the lower
 labels and the input letter may determine the write, which then maps each
 entire cell into its prescribed successor cell.
 \item A joint decoder recovers the target state from the reachable labels for
 every input history. The decoder therefore commutes with each input-letter
 transition.
\end{enumerate}
Complete the local label maps with sinks as in the exact case. Suppose that a
word cycles through distinct labels. Starting at any point of a cell on the
cycle, iterate the corresponding composition $T$. The orbit stays in the bounded
union of the cycle cells, and the distance between successive points is at least
the cell separation. Summing \eqref{eq:increments} forward gives
$d_{j+1}-d_j\to0$. For each fixed $m$, we obtain
$z_{j+m}-z_j=m d_j+o(1)$ as $j\to\infty$. Boundedness then gives
$\limsup_j\norm{d_j}\le\diam(\text{orbit})/m$. Taking $m\to\infty$ contradicts
the positive separation. The joint decoder makes the target automaton a quotient
of the reachable label cascade, so the exact argument now applies. When the
reachable joint state set is finite and the writes are averaged, singleton
cells for the local states satisfy these conditions.

\noindent\textbf{A counterexample for arbitrarily accurate joint codes.}
Consider two scalar TTT layers over a unary alphabet, with identity readouts,
no decay, and no momentum. On the repeated letter, the lower layer takes
a step of size $3/2$ on $u^2/2$, giving $u_t=-u_{t-1}/2$. The upper layer
takes a unit step on $\ell_u(v)=(v-\operatorname{sgn}u)^2/2$, giving
$v_t=\operatorname{sgn}u_t$ with $\operatorname{sgn}0=1$. Both objectives
have curvature one in the state of their own layer. The writes share a strict
stability margin $\delta=1/2$, the reachable states are bounded, and the
readouts are Lipschitz.

Start at $(b,1)$ with $0<b<1/4$. At every time $t$, the joint state is within
$\varepsilon=b$ of $(0,(-1)^t)$. The two prototypes form a set with separation
and diameter $2$, and the input letter exchanges the two target states. We can
take $b$ arbitrarily small while keeping the stability margin, the prototype
separation, and the cycle length fixed. The stack computes parity without
attention for every such $b$.

The upper objective is smooth in $v$ for each fixed $u$, as required by
Assumption~\ref{ass:reg}. As a function of the lower signal $u$, however, it
has a discontinuity at zero, the limit of the lower trajectory. To see the
effect of this discontinuity, replace the sign function by
$s_\tau(u)=\max(-1,\min(1,u/\tau))$, with $0<\tau<b$. Both stacks produce
the same upper outputs $\pm1$ through $\lfloor\log_2(b/\tau)\rfloor$ writes.
Thereafter the continuous upper output approaches zero, while the
discontinuous stack retains an exact parity code in its upper coordinate.
This distinction matters because Theorem~\ref{thm:hybrid} requires a code in
the \emph{joint} state.

\begin{proof}[Proof of Corollary~\ref{cor:hybrid}]
For an alphabet generating $G$, the identity word problem has syntactic monoid
$G$. To distinguish any two group elements, we append a word representing the
inverse of one of them. Thus $G$ divides the transition monoid of every
accessible automaton recognizing the identity word problem. Each simple
composition factor of $G$ divides $G$ and therefore, by
Theorem~\ref{thm:hybrid}, divides an attention monoid.
\end{proof}

\subsection{Output variation in finite-depth nonconvex stacks}
\label{app:depth}

\begin{theorem}[Sublinear output variation at fixed depth]
\label{thm:depth}
Consider $d$ TTT layers with a local input to the bottom layer and Lipschitz
token-wise maps. Assume that each readout $g(W,u)$ is jointly Lipschitz in the
fast weights and the input on the reachable closure. For each fixed input $u$,
suppose there is an energy $F_u(Z)$ on the state, including the buffer when
present. On the product of the reachable state and input sets, these energies
have a common bounded range and are uniformly Lipschitz in $u$. Assume that
every update with input $u$ satisfies
$F_u(Z_{t+1})\le F_u(Z_t)-c\norm{W_{t+1}-W_t}^2$ for a common $c>0$.
For ordinary gradient steps without decay or momentum, we may take $F_u=\ell_u$
if the losses satisfy the stated range and input-Lipschitz bounds, the step
sizes are bounded, and the layer has a strict stability margin.

Let $V_d(n)=\sum_{t<n}\norm{o^{(d)}_{t+1}-o^{(d)}_t}$ denote the total
variation of the output of layer $d$ on $\sigma^n$. Then
$V_d(n)=O\big(n^{1-2^{-d}}\big)$. Parity requires $V_d(n)\ge(n-1)D_o$,
so no such fixed-depth stack computes parity with a fixed positive output
margin $D_o$.
\end{theorem}

\begin{proof}
Let $u^{(\ell)}_t$ be the input to layer $\ell$ at position $t$, for
$\ell=1,\dots,d$. Write $V_\ell(n)=\sum_{t<n}\norm{u^{(\ell+1)}_{t+1}-u^{(\ell+1)}_t}$
for the output variation of layer $\ell$, using the top-layer output when
$\ell=d$. Assumption~\ref{ass:local} gives $V_0(n)=O(1)$ on $\sigma^n$.

At position $t+1$, the layer updates $Z_t$ to $Z_{t+1}$ using $u_{t+1}$.
In the descent bound for that input, we add and subtract $F_{u_t}(Z_t)$,
then sum over $1\le t<n$ to obtain
\[
 c\sum_{t<n}\norm{W_{t+1}-W_t}^2
 \le B+G\sum_{t<n}\norm{u_{t+1}-u_t}= B+G V_{\ell-1}(n).
\]
Here $B$ bounds the difference between the endpoint energies, and $G$ bounds
the Lipschitz constant of the energy in its input. Applying Cauchy--Schwarz
and the joint Lipschitz bound on the readout gives
\[
 V_\ell(n)\le a\sqrt{n(B+G V_{\ell-1}(n))}+b V_{\ell-1}(n).
\]
Suppose $V_{\ell-1}(n)=O(n^{1-2^{-(\ell-1)}})$. The first term is then
$O\big(\sqrt{n\cdot n^{1-2^{1-\ell}}}\big)=O(n^{1-2^{-\ell}})$, and the
second term has a smaller exponent. Induction gives
$V_\ell(n)=O(n^{1-2^{-\ell}})$. To report parity on $\sigma^n$ with margin
$D_o$, the readout must move between distinct decision regions at every step.
This requires $V_d(n)\ge (n-1)D_o=\Theta(n)$, whereas
$n^{1-2^{-d}}=o(n)$ for fixed $d$.
\end{proof}

\subsection{Deterministic rounding and fixed-margin counting}
\label{app:round}

Once the repeated letter fills the local input window, the layer receives a
fixed input $x$. We measure each write error along the actual trajectory
relative to the exact update at the \emph{current stored state}. The error
may depend on the entire history. With $\Delta_t=W_{t+1}-W_t$, the
implemented update takes the form
\begin{equation}
 \Delta_t=\nu\Delta_{t-1}-\eta\nabla F(W_t)+r_t,\qquad
 a=1-\nu-\eta L_F/2>0 ,
 \label{eq:rounded-step}
\end{equation}
where $F$ is $L_F$-smooth and bounded below, $\eta>0$, and $0\le\nu<1$.
For a gradient step without decay or momentum, $F$ is the inner loss and
$\nu=0$. Under the update order in Definition~\ref{def:ttt}, we can
eliminate the buffer on a constant-input run to obtain
\[
 \nu=\alpha\mu,\qquad
 F(W)=\ell_x(W)+\frac{(1-\alpha)(1-\mu)}{2\eta}\norm{W}^2,\qquad
 L_F=L_x+(1-\alpha)(1-\mu)/\eta
\]
as a valid choice of parameters and smoothness bound. Thus $\beff\le2-\delta$
implies $a\ge(1-\mu)\delta/2$. To distinguish the two sources of error, write
$M_{t+1}=\mu M_t-\eta\nabla\ell_x(W_t)+m_t$ and
$W_{t+1}=\alpha W_t+M_{t+1}+s_t$. Substituting
$M_t=W_t-\alpha W_{t-1}-s_{t-1}$ gives $r_t=m_t+s_t-\mu s_{t-1}$.
If the buffer and weight errors have norms at most $r_M$ and $r_W$,
respectively, then $\norm{r_t}\le r_M+(1+\mu)r_W$. When the preceding
prefix uses different gates, we begin the recurrence after the first write
with the fixed gates. This adds at most one step to the length bound.

\begin{theorem}[Counting with deterministic write errors]
\label{thm:round}
For the update in \eqref{eq:rounded-step}, define the energy by $E_t=F(W_t)+\nu\norm{\Delta_{t-1}}^2/(2\eta)$
and $B_0=E_0-\inf F$. Suppose that at each step the implemented readout lies
within $e_o$ of $g(W_t,x)$, where $g(\cdot,x)$ is $\Lambda$-Lipschitz on the
stored states. For $\Lambda>0$ and output regions separated by $D_o>2e_o$,
set $h=(D_o-2e_o)/\Lambda$. Let $N(n)$ count the switches between consecutive
readouts at times $0,\ldots,n$. Then
\begin{equation}
 N(n)\le \frac{2\eta B_0}{a h^2}
       +\frac{1}{a^2h^2}\sum_{t<n}\norm{r_t}^2 .
 \label{eq:round-switch}
\end{equation}
For square-summable errors, the resulting switch bound is uniform in the run
length. Suppose that the required label changes on every update, as it does
for parity or for a counter that reports its residue at each step. A uniform
error bound $\norm{r_t}\le r<ah$ then gives
\begin{equation}
 n\le\frac{\eta B_0}{h(ah-r)} .
 \label{eq:round-parity}
\end{equation}
Both bounds apply once the local input is constant. Filling the input window
adds a prefix of fixed length. The zero-momentum example below attains the
threshold $r=ah$, so the strict threshold is sharp over this class of updates
and norm-bounded errors.
\end{theorem}

\begin{proof}
Applying the smoothness inequality for $F$ and substituting \eqref{eq:rounded-step} gives
\[
 \eta(F(W_{t+1})-F(W_t))
 \le \nu\langle\Delta_{t-1},\Delta_t\rangle
   -(1-\eta L_F/2)\norm{\Delta_t}^2+\langle r_t,\Delta_t\rangle .
\]
We add the change in the kinetic term and complete the square to obtain
\begin{equation}
 \eta(E_{t+1}-E_t)
 \le -a\norm{\Delta_t}^2
      -\tfrac{\nu}{2}\norm{\Delta_t-\Delta_{t-1}}^2+\langle r_t,\Delta_t\rangle .
 \label{eq:round-descent}
\end{equation}
At a switch, the triangle inequality gives $\norm{\Delta_t}\ge h$. We use
$\langle r_t,\Delta_t\rangle\le a\norm{\Delta_t}^2/2+\norm{r_t}^2/(2a)$
in \eqref{eq:round-descent}, sum over all updates, and apply $E_n\ge\inf F$
to obtain \eqref{eq:round-switch}. When every step switches and $r<ah$,
$\eta E_t$ decreases by at least $h(ah-r)$ at each step. Summing these
decreases proves \eqref{eq:round-parity}. If $\Lambda=0$ and $D_o>2e_o$,
all implemented readouts lie within $e_o$ of a single value, so no switch
is possible.
\end{proof}

\noindent\textbf{Sparse switches and periodic labels.}
With a uniform error bound $r$, \eqref{eq:round-switch} bounds the asymptotic
fraction of updates that switch by $(r/(ah))^2$. Suppose that every correct run
of the target task requires $N(n)\ge pn-b$, where $p>0$ and $b\ge0$.
Combining the two bounds gives
\[
 n\le\frac{2\eta B_0/(ah^2)+b}{p-(r/(ah))^2}
 \quad\text{if}\quad r<ah\sqrt p .
\]
For the binary identity test, start at the identity and repeatedly apply an
element of order $m\ge2$. Each complete block of $m$ updates gives two switches,
so we may take $p=2/m$ and $b=2$. We also obtain a length-independent bound
for sparse switches if the relative error satisfies
$\norm{r_t}\le\theta a\norm{\Delta_t}$ at every $t$ for some $\theta<1$.
In that case \eqref{eq:round-descent} gives $N(n)\le\eta B_0/((1-\theta)ah^2)$.

\noindent\textbf{Readout every $k$ writes.}
Suppose we require correct labels only at times $0,k,\dots,mk$. If two
successive readouts have different labels, the intervening block $I$ satisfies
$\|\sum_{t\in I}\Delta_t\|\ge h$. By Cauchy--Schwarz,
$S_I=\sum_{t\in I}\norm{\Delta_t}^2\ge h^2/k$. Suppose every pair of successive
readouts has different labels and $\norm{r_t}\le r<ah/k$. Summing
\eqref{eq:round-descent} over one block gives a decrease in $\eta E$ of at least
$a S_I-r\sqrt{kS_I}\ge(a-kr/h)S_I\ge h(ah/k-r)$. Summing over blocks gives
\begin{equation}
 m\le\frac{\eta B_0}{h(ah/k-r)} .
 \label{eq:round-stride}
\end{equation}
For arbitrary sampled labels, combine the block estimate with \eqref{eq:round-descent}. The number of changes is at most
$2k\eta B_0/(ah^2)+k\sum_{t<mk}\norm{r_t}^2/(a^2h^2)$.
For $k>1$, the error threshold above is a sufficient condition. In particular,
if we read parity at an even stride, all sampled labels coincide, so these
readouts impose no bound on the counting length.

\noindent\textbf{Sharpness under fixed-point rounding.}
For $F(w)=w^2/2$, $\eta=2-\delta$, and $0<\delta<1$, the exact update sends
$w$ to $-(1-\delta)w$ and $a=\delta/2$. Start at $h/2$ and use the identity
readout without error. The residual $r_t=-\delta W_t$ sustains the two-cycle
$\{h/2,-h/2\}$ with $\norm{r_t}=ah$. At $\delta=1/4$, ordinary rounding to
the nearest integer attains equality on $\{-1,1\}$ by mapping $\mp0.75$ to $\mp1$.

We can also compare the bound with the rounded projection of
\citet[Lemma~3]{petty2026statebench}. The exact projection matrix and the two
stored states are
\[
 A=\frac1{25}\begin{pmatrix}16&12\\12&9\end{pmatrix},\qquad
 u=(9,8)^\top/25,\qquad v=(10,7)^\top/25 .
\]
The matrix satisfies $A^2=A$ and represents a unit gradient step on a
quadratic with $L_F=1$. Rounding each product to the nearest multiple of
$1/25$ before summing sends $u$ to $v$ and $v$ to $u$. The corresponding
write residuals are $(10,-5)^\top/625$ and $(-19,17)^\top/625$.
For the identity readout, $h=\sqrt{2}/25$ and $a=1/2$. The largest residual
norm is $\sqrt{650}/625$, which exceeds the threshold $ah=\sqrt{2}/50$.
The gate range constrains the nominal operator. To apply \eqref{eq:round-parity}
to an implementation, we also need bounds on its write and readout errors
in the stated norms. In Proposition~\ref{prop:noise}, we consider
independent noise in place of a deterministic error bound.

\section{Reflections, counting horizons, and numerical precision}

\subsection{Proof of Theorem~\ref{thm:edge}}

\begin{proof}
Take $\alpha=1$, $\mu=0$, and $k\ne0$. For $\ell(W)=\frac12\norm{Wk-v}^2$,
the gradient is $\nabla\ell(W)=(Wk-v)k^\top$ and its Lipschitz constant is
$L=\norm{k}^2$. A step of size $\eta=\beff/\norm{k}^2$ therefore gives
$W\mapsto W(I-\beff\hat k\hat k^\top)+\beff v\hat k^\top/\norm{k}$.
For $\beff=2$ and $v=0$, the update reduces to $W\mapsto WR_k$, where
$R_k=I-2\hat k\hat k^\top$ is the Householder reflection across
$\hat k^\perp$ and satisfies $R_k^2=I$.

(i) Initialize $W_0=I_5$ and take the ten transpositions as generators.
For the transposition $(i\,j)$, the key $(e_i-e_j)/\sqrt2$ gives the
corresponding $5\times5$ permutation matrix
\citep[Theorem~3]{grazzi2025unlocking}. By multiplying on the right at
each step, we store the product of the generators in input order.
The scalar readout $\operatorname{tr}(W)$ equals five at the identity
and at most three at every other permutation. A threshold of four therefore
decides the word problem with a fixed output gap. The $\NC$-hardness under $\AC$ reductions follows from \citet{barrington1989bounded}.

(ii) For $r$ key--value pairs with zero target values, the loss
$\ell(W)=\frac12\sum_{i\le r}\norm{Wk_i}^2$ has gradient $W\sum_i k_ik_i^\top$.
With orthonormal keys, the gradient has Lipschitz constant $1$. A step of size
$\eta=2$ gives $W\mapsto W\big(I-2\sum_i k_ik_i^\top\big)$, a reflection
with $-1$ eigenspace $\mathrm{span}\{k_i\}$. Encode the states by standard
basis vectors. In each cycle of the prescribed permutation, index the states
in cycle order by $j\in\mathbb Z/m\mathbb Z$. The involutions $j\mapsto-j$
and $j\mapsto1-j$, applied in that order, give $j\mapsto j+1$.
Combining the first involutions across disjoint cycles and then the second
gives two orthogonal involutions. Each has the form $I-2P$, where $P$
projects orthogonally onto its negative eigenspace. The corresponding two
writes implement the prescribed permutation. For the trivial involution,
we use the identity write.
\end{proof}

\begin{proof}[Proof of Corollary~\ref{cor:order}]
For a fixed symbol, the affine delta-rule update is
$A(W)=W+ \beta(v-W\hat k)\hat k^\top$. It preserves every component
orthogonal to $\hat k$. The residual along the key, $e=W\hat k-v$, obeys
$e'=(1-\beta)e$. On a periodic orbit, either $e=0$ or $(1-\beta)^m=1$ for
some $m\ge1$. The only real roots of unity are $1$ and $-1$, so the period
is at most two. Thus one fixed symbol cannot cycle through $m\ge3$ distinct
code points under this update.

For two writes, choose unit vectors $a_1,a_2$ with
$\angle(a_1,a_2)=\theta/2$. Their reflections compose to a rotation through
angle $\theta$ in $\mathrm{span}\{a_1,a_2\}$, with $R_{a_1}R_{a_2}$ acting
as the identity on the orthogonal complement. Taking $\theta=2\pi/m$ and
using the $m$-th roots of unity as code points in this plane realizes
$\mathbb{Z}_m$ exactly. At $\beff=2-\delta$ with $0<\delta<1$, each factor
$I-(2-\delta)a_ia_i^\top$ has singular values $1$ and $1-\delta$ on the plane.
Each factor strictly contracts every vector outside its fixed line.
A unit vector could retain its norm under the product only if both factors
fixed it. The two fixed lines intersect only at zero, so compactness of
the unit circle gives a product norm strictly less than one on the plane.
The determinant of this restriction, $(1-\delta)^2$, gives the area
contraction. The contraction of an individual vector also depends on the
angle between the two axes.

\end{proof}

\subsection{Proof of Proposition~\ref{prop:margin}}

\begin{proof}
Set $q=1-\delta$. The sign of $x_t=(-q)^t A$ gives parity, and the magnitude
$|x_t|=Aq^t$ decreases with $t$. All readouts through time $n$ lie in their
prescribed regions exactly when $Aq^n\ge D_o/2$. Solving for the largest such
integer $n$ gives the stated horizon. The reachable set has diameter $(1+q)A$,
so the general switching bound is $O(\delta^{-1}(A/D_o)^2)$ on this orbit.
For $F(x)=x^2/2$, $\eta=1+q=2-\delta$, $\mu=0$, and $\alpha=1$, the initial
energy gap is $B=A^2/2$. The sum of squared increments is
\[
 \sum_{t\ge0}|x_{t+1}-x_t|^2
 =\frac{(1+q)^2 A^2}{1-q^2}
 =\frac{(2-\delta)A^2}{\delta}
 =\frac{2\eta B}{\delta}.
\]
Thus this scalar trajectory attains the movement bound in Lemma~\ref{lem:budget}
for every $0<\delta<1$.
\end{proof}

\subsection{Independent noise and readout length}
\label{app:noise-proof}

\begin{proposition}[Independent noise and readout length]
\label{prop:noise}
Consider $x_{t+1}=-(1-\delta)x_t+\xi_t$ with $x_0=A>0$. Assume that the
noise variables $\xi_t$ are independent, with mean zero and common variance
$\varepsilon^2>0$. For a fixed $c>0$, let $L^\star$ be the last time at which
the magnitude of the mean state is at least $c$ standard deviations. At
$\delta=0$, we have $L^\star=\lfloor A^2/(c^2\varepsilon^2)\rfloor$.
For fixed $0<\delta<1$, $L^\star$ grows logarithmically with $1/\varepsilon$
as $\varepsilon$ tends to zero.
\end{proposition}

\begin{proof}
Let $q=1-\delta$. Iterating the recurrence and using independence gives
$|\mathbb{E}x_t|=Aq^t$ and $\operatorname{Var}(x_t)=\varepsilon^2\sum_{j=0}^{t-1}q^{2j}$.
For $q=1$, the signal-to-noise criterion reduces to
$A^2\ge c^2\varepsilon^2 t$. For $0<q<1$, it becomes
$A^2 q^{2t}\ge c^2\varepsilon^2(1-q^{2t})/(1-q^2)$, which gives
\[
 L^\star=\left\lfloor
 \frac{\log\!\left(1+A^2(1-q^2)/(c^2\varepsilon^2)\right)}
 {-2\log q}\right\rfloor .
\]
For fixed $c$, small $\delta$, and $A\sqrt{\delta}/\varepsilon\gg1$, we recover
the $\Theta(\delta^{-1}\log(A\sqrt{\delta}/\varepsilon))$ dependence. The
finite-time formula also covers crossings of the signal-to-noise threshold
before the variance approaches its limiting value. With Gaussian noise, the
sign is correct with probability at least $\Phi(c)$ at each individual time
through $L^\star$, where $\Phi$ is the standard normal distribution function.
For the trained layers in Section~\ref{sec:exp:margin}, we determine the
counting length from the token-accuracy cutoff in Appendix~\ref{app:exp}.
\end{proof}

\section{Experimental protocol}
\label{app:exp}

We report sample SDs across the indicated seeds, demonstration blocks,
paragraphs, or items. For paired interventions, we compute differences
within pairs before summarizing or rounding.

\subsection{Tasks and measurements in trained layers}

We measure token accuracy on parity, sequences of $S_5$ transpositions,
and counting modulo five. One-bit flip-flop \citep{liu2023flipflop} and
four-key, four-value recall each admit a solution that overwrites a stored
value. We define $L^\star$ as the longest tested length with at least $95\%$
token accuracy. To test extrapolation, we fix the training length and evaluate
up to $4096$ tokens. In the matched-length experiment, we train a separate
model at each length and test it on new sequences of that length
(Appendix~\ref{app:res:margin}). For each token, head, and layer with $\mu<1$,
we compute $(\eta_t\widehat L_t+1-\alpha_t)/(1-\mu)$
(Definition~\ref{def:beff}). We use the known curvature for linear writes
and otherwise estimate it by power iteration on inner-loss Hessian--vector
products. We report the $95$th percentile of $\beff$ on held-out tokens and
the fraction of writes above $1.9$ (Appendix~\ref{sec:exp:edge}).

\subsection{Model checkpoints and interventions on natural text}
\label{app:exp:real}

\paragraph{Research checkpoints.}
We identify the gate range of 33 public linear-attention checkpoints from
their configurations or implementations. Two additional repositories lacked
a configuration file. For both $340$M checkpoints, we measure gate values
after activation at each head and Householder step on 98k WikiText-103
validation tokens \citep{merity2017pointer} in bfloat16. To impose $\beta\le c$
on the extended-range model, we cap gate logits at $\mathrm{logit}(c/2)$ in
every layer. We score 302 windows of 2047 tokens, each preceded by BOS, from
the validation and test splits. For closing-quote NLL, we require balanced,
standalone quotes and a paragraph start in the same window. This excludes
19 of 1072 quote lines and leaves 2284 closing quotes.

\paragraph{Matched quote edits.}
Of 1053 WikiText-103 lines with balanced standalone double quotes, 948 qualify
for the single-edit comparison and 528 for the comparison with additional
quotations. We score each edited paragraph separately from BOS. We retokenize
all versions with each of the five tokenizers (the two $340$M models share
one) and require one token per quote. We match the token suffix from just
before the first original opening quote and score the matching closing quote
with a float32 output head. For the first comparison, we sample an eligible
alphabetic word uniformly, excluding the first word and leaving at least one
word before the opening quote. We either insert an unmatched quote before
the sampled word or enclose it in quotes. For the second comparison, we
greedily form nonoverlapping two-word slots starting with an alphabetic word
and ending at least eight words before the opening quote. We select thirteen
evenly spaced slots, apply the paired edit at the first, and insert closed
quotations at the last $m$ slots for $m\in\{0,1,2,4,8,12\}$. The last
intervening quotation occupies the same slot for all $m\ge1$.

\paragraph{Language models and inference settings.}
We evaluate Qwen3.5-9B-Base and Qwen3.5-27B \citep{qwen2026qwen35},
Kimi-Linear-48B-A3B-Base \citep{kimi2025linear}, and RWKV7-G1l-7.2B
\citep{peng2025rwkv7,rwkv2026g1l} with the reference PyTorch kernels in
\textsc{transformers}~5.24. We run hybrids in bfloat16 with SDPA and RWKV-7
in float32. For Kimi Linear, we use ungrouped expert matrix multiplication.
We batch all versions of each item together. Halving the batch size changes
the mean paired quote effects in Qwen3.5-9B by less than $.001$ nats. We
use the BOS token when available and \texttt{<|endoftext|>} otherwise. We
record recurrent gates on 64 WikiText-103 validation windows of 1024 tokens
and use 32 windows to estimate changes in overall NLL.

\paragraph{Attention and recurrence cuts.}
We cut at the first token of the word after the insertion, where the paired
sequences have identical suffixes. In each attention layer, queries at or
after the cut can attend to BOS and to causal keys at or after the cut. For
the recurrence cut, we initialize the second segment with the state after
BOS alone and restart the causal convolution from zero. An unrestricted
mask reproduces baseline scores exactly for Qwen3.5 and within $.0001$ nats
on average for Kimi Linear. Restarting recurrence reproduces the scores
from processing the segments separately. For overall NLL, we cut at token
512 and score the next 511 tokens.

\paragraph{RWKV-7 eigenvalue floors.}
Proposition~\ref{prop:rwkv} gives the symmetric representation
$\mathrm{Diag}(w)-zz^\top$ with $z_i^2=a_i\kappa_i^2$. If the secular
equation has a root in $(\rho-1,\min_i w_i)$, we estimate the smallest
eigenvalue by 40 bisection steps. Otherwise, we use $\min_i w_i$. On sampled
transitions, our estimates agree with a direct eigensolver to within $10^{-6}$.
For a floor $\tau\le0$, let $h_\tau=\sum_i a_i\kappa_i^2/(w_i-\tau)$.
Scaling $a$ by $s$ scales the rank-one term by $s$, so the floor holds
exactly when $s h_\tau\le1$. We use the largest admissible scale in $[0,1]$,
$\min(1,1/h_\tau)$, preserving transitions already above the floor. We vary
the floor from $-.3$ to zero in Figure~\ref{fig:mech}.

On natural text, we apply the zero floor to all tokens, only to tokens
containing a double quote and their immediate successors, or only to
the remaining tokens. Four controls modify transitions with nonnegative
original spectra. We shuffle the clamp factors across an equal number of
randomly chosen transitions with a fixed seed, assign the strongest factors
to the largest eligible $h_0$, or use that ranking to match the trace change
$(1-s)\sum_i a_i\kappa_i^2$ for each clamped transition. The fourth control
repeats the trace matching with both sets restricted to quote tokens and
their successors (Table~\ref{tab:app-prod-parity}).

\subsection{Variable-length state tracking}
\label{app:exp:ic}

\paragraph{Prompts and paired comparisons.}
Each prompt gives the automaton rules and twelve examples of one to six
random moves, with answers balanced across states. For the edit and delay
comparisons, we insert 8 to 32 extra waits at a random position in three
examples. The length experiment uses the original examples. We score each
single-token answer with a float32 output head on 64 items per condition.
We seed each item with the CRC-32 checksum of its grid coordinates, sharing
demonstrations, waits, and scoring batches across paired versions.

In the length experiment, we score $(\sigma\,\texttt{wait}^g)^n$ for
$n=0,\ldots,64$ and $g\in\{0,8\}$. We seed each demonstration block by
task, gap, and block ID and hold it fixed across lengths. Within each block,
we average recall equally across correct states at lengths 16--64, then
report the mean and sample SD of balanced accuracy across blocks. For matched
resets, we alternate \texttt{up} and \texttt{down} to give the same correct
states as repeated flips. For edit comparisons, we use $k\in\{0,1,2,3,4,6,8\}$
subsequent moves and $g\in\{0,32,160\}$. We start with zero to three waits
and draw the $k+1$ gaps uniformly from $[g,3g/2]$. For the finer delay grid,
we use $k\in\{0,1\}$ and $g\in\{0,4,8,16,32,64,128\}$.

\paragraph{Attention window.}
We allow a query at position $i$ to attend to a causal key $j\le i$ if
$i-j<W$ or if $j$ belongs to the shared prompt prefix. We take the longest
common token prefix of the paired versions, which includes BOS, the
instructions, and the demonstrations. At $W=10^5$, we recover the unrestricted
scores exactly. When we also mask the rules and examples, the edit effect
falls to zero after either a toggle or an identity move.

\section{Supplementary experimental results}
\label{app:results}

\subsection{Numerical checks on explicit constructions}
\label{app:audit}

We check the movement budget, counting accuracy, and noise dependence in
layers with explicitly specified parameters (Table~\ref{tab:e0}). At noise
standard deviation $\varepsilon=.02$, the longest tested sequence with at
least $95\%$ token accuracy has $1840$ tokens at the stability boundary and
$55$ at $\delta=.1$.

\begin{table}[htbp]
\centering\small
\caption{Numerical checks on explicit constructions. $L^\star$ is the longest tested length with at least $95\%$ token accuracy.}
\label{tab:e0}
\begin{tabular}{@{}llr@{}}
\toprule
Construction & Measurement & Result \\
\midrule
Lem.~\ref{lem:budget}, scalar orbit & squared movement / budget & $1.000$ \\
Lem.~\ref{lem:budget}, nonconvex MLP memory & squared movement / budget & $0.23$ \\
Prop.~\ref{prop:margin}, scalar parity & slope of $\log L^\star$ against $\log\delta$ &
$-1.05$ ($\varepsilon=.001$), $-.98$ ($.01$) \\
Thm.~\ref{thm:edge}, $S_5$ with reflections & accuracy at length $4096$ & $1.000$ \\
Prop.~\ref{prop:noise}, boundary & slope of $\log L^\star$ against $\log\varepsilon$ & $-2.08$ ($R^2=.997$) \\
Prop.~\ref{prop:noise}, $\delta=.1$ & linear fit of $L^\star$ against $\log(1/\varepsilon)$ & $R^2=.998$ \\
\bottomrule
\end{tabular}
\end{table}

\subsection{Stability margins and counting accuracy in synthetic layers}
\label{app:res:margin}

We compare gate ranges in a single layer with $d_{\mathrm{head}}=32$ and no
positional encoding (Table~\ref{tab:e1}). For each of three seeds, we train
at length $128$ for $4000$ AdamW steps with a learning rate of $10^{-3}$
\citep{loshchilov2019adamw} and test lengths up to $4096$. With the default
gate in Example~\ref{ex:gdn}, the model learns flip-flop and scores near
chance on parity and $S_5$. Parity remains near chance after $20{,}000$ steps.
Extending the gate range toward $2$ lets the model learn both permutation tasks.

\begin{table}[t]
\centering
\small
\caption{Token accuracy after training at length $128$ (medians across three seeds).
The gate range sets $\delta_{\min}=2-\sup\beff$. A dagger marks settings in which accuracy never reaches $95\%$ at any tested length.}
\label{tab:e1}
\begin{tabular}{@{}llccrccc@{}}
\toprule
Task & Gate range & $\delta_{\min}$ & Train & $L^\star$ & $128$ & $512$ & $2048$ \\
\midrule
parity & $(0,1)$   & $1.00$ & $.509$ & $\dagger$ & $.504$ & $.502$ & $.499$ \\
       & $(0,1.5)$ & $0.50$ & $.640$ & $\dagger$ & $.635$ & $.535$ & $.507$ \\
       & $(0,1.9)$ & $0.10$ & $1.00$ & $256$     & $1.00$ & $.745$ & $.562$ \\
       & $(0,2)$   & $0$    & $1.00$ & $512$     & $1.00$ & $1.00$ & $.672$ \\
       & $(1,2)$   & $0$    & $1.00$ & $512$     & $1.00$ & $.994$ & $.627$ \\
\midrule
$S_5$  & $(0,1)$   & $1.00$ & $.234$ & $\dagger$ & $.234$ & $.208$ & $.203$ \\
       & $(0,1.5)$ & $0.50$ & $.409$ & $\dagger$ & $.392$ & $.248$ & $.213$ \\
       & $(0,1.9)$ & $0.10$ & $1.00$ & $128$     & $1.00$ & $.574$ & $.299$ \\
       & $(0,2)$   & $0$    & $1.00$ & $512$     & $1.00$ & $1.00$ & $.578$ \\
       & $(1,2)$   & $0$    & $1.00$ & $512$     & $1.00$ & $1.00$ & $.596$ \\
\midrule
flip-flop & $(0,1)$   & $1.00$ & $1.00$ & $2048$ & $1.00$ & $1.00$ & $1.00$ \\
          & $(0,1.5)$ & $0.50$ & $1.00$ & $2048$ & $1.00$ & $1.00$ & $1.00$ \\
          & $(0,1.9)$ & $0.10$ & $1.00$ & $2048$ & $1.00$ & $1.00$ & $.973$ \\
          & $(0,2)$   & $0$    & $1.00$ & $2048$ & $1.00$ & $1.00$ & $.998$ \\
          & $(1,2)$   & $0$    & $1.00$ & $4096$ & $1.00$ & $1.00$ & $1.00$ \\
\bottomrule
\end{tabular}
\end{table}

\paragraph{Training length and extrapolation.}
When we train at length $32$, the longest solved parity sequence grows as we
reduce $\delta$, then plateaus at $128$ for $\delta\le .10$. At a margin of
$.016$, increasing the training length from $64$ to $256$ extends the solved
length to $1024$ in the longest runs. To isolate the effect of the margin at
the training length, we train a separate model for each length and margin in
Table~\ref{tab:e1h} (Figure~\ref{fig:synth}a). At each length, we test all
models on the same 64 held-out sequences.

\begin{table}[t]
\centering
\small
\caption{Held-out parity accuracy at the training length (mean $\pm$ SD across three seeds).
Bold entries indicate mean accuracy of at least $.95$. We measure the minimum
interclass distance $D_{\min}$ at a common length that all models fit.}
\label{tab:e1h}
\begin{tabular}{@{}lcccccr@{}}
\toprule
 & \multicolumn{5}{c}{$L_{\mathrm{train}}$} & \\
\cmidrule(l){2-6}
$\delta$ & $16$ & $32$ & $64$ & $128$ & $256$ & $D_{\min}$ \\
\midrule
$0.60$ & $\mathbf{1.000}\pm.001$ & $.917\pm.054$ & $.715\pm.027$ & $.606\pm.012$ & $.550\pm.003$ & $<.0005$ \\
$0.40$ & $\mathbf{1.000}\pm0$ & $\mathbf{1.000}\pm.0003$ & $.905\pm.051$ & $.676\pm.006$ & $.596\pm.003$ & $.049$ \\
$0.30$ & $\mathbf{1.000}\pm0$ & $\mathbf{1.000}\pm0$ & $\mathbf{.991}\pm.005$ & $.759\pm.020$ & $.642\pm.011$ & $.137$ \\
$0.20$ & $\mathbf{1.000}\pm0$ & $\mathbf{1.000}\pm0$ & $\mathbf{1.000}\pm0$ & $.941\pm.002$ & $.735\pm.016$ & $.266$ \\
$0.15$ & $\mathbf{1.000}\pm0$ & $\mathbf{1.000}\pm0$ & $\mathbf{1.000}\pm0$ & $\mathbf{1.000}\pm.0004$ & $.817\pm.018$ & $.368$ \\
$0.10$ & $\mathbf{1.000}\pm0$ & $\mathbf{1.000}\pm0$ & $\mathbf{1.000}\pm0$ & $\mathbf{1.000}\pm0$ & $\mathbf{.981}\pm.012$ & $.476$ \\
$0.05$ & $\mathbf{1.000}\pm0$ & $\mathbf{1.000}\pm0$ & $\mathbf{1.000}\pm0$ & $\mathbf{1.000}\pm0$ & $\mathbf{1.000}\pm0$ & $.584$ \\
\bottomrule
\end{tabular}
\end{table}

At fixed amplitude and readout gap, the scalar counting horizon grows in
proportion to $1/\delta$ (Proposition~\ref{prop:margin}). Across the $35$
conditions, fitting $\mathrm{acc}=\tfrac12+\tfrac12(1+(L\delta^p/x_0)^s)^{-1}$
with $p=1$ gives $R^2=.960$. At matched $L\delta$, models with smaller
margins score higher. Allowing $p$ to vary captures this difference
($p=1.27$, $R^2=.978$). At a common length that all models fit, the minimum
interclass distance $D_{\min}$ falls as $\delta$ grows, while $D_{\max}$
stays between $1.6$ and $1.9$. In the scalar bound, the resulting increase
in $\log(D_{\max}/D_{\min})$ would give a shallower dependence on $\delta$
than we observe.

\subsection{Learned step sizes near the stability boundary}
\label{sec:exp:edge}

We allow the effective step size to approach $2$ and set the initial step
$\beta_0$ through the gate bias (Table~\ref{tab:e2}). On parity and $S_5$,
the models learn writes close to the stability boundary even from $\beta_0=.1$.
On $S_5$, the gate approaches the boundary before training accuracy exceeds
$.28$. On flip-flop and four-key, four-value recall, at most $0.8\%$ of
writes exceed $1.9$ in any run.

\begin{table}[t]
\centering
\small
\caption{Effective step sizes on held-out tokens (medians across three seeds).
We report the $95$th percentile (p95) and the fraction of tokens with $\beff>1.9$.
All runs reached $100\%$ training accuracy.}
\label{tab:e2}
\begin{tabular}{@{}llcccc@{}}
\toprule
 & & \multicolumn{4}{c}{$\beta_0$ at initialization} \\
\cmidrule(l){3-6}
Task & & $0.1$ & $0.5$ & $1.0$ & $1.9$ \\
\midrule
parity    & $\beff$ p95 & $1.997$ & $1.988$ & $1.984$ & $1.983$ \\
          & $\Pr[\beff{>}1.9]$ & $.494$ & $.494$ & $.494$ & $.992$ \\
$S_5$     & $\beff$ p95 & $1.998$ & $1.995$ & $1.995$ & $1.991$ \\
          & $\Pr[\beff{>}1.9]$ & $.992$ & $.992$ & $.992$ & $1.00$ \\
\midrule
flip-flop & $\beff$ p95 & $0.986$ & $1.097$ & $1.193$ & $1.823$ \\
          & $\Pr[\beff{>}1.9]$ & $.000$ & $.000$ & $.000$ & $.000$ \\
recall    & $\beff$ p95 & $1.036$ & $1.083$ & $1.156$ & $1.684$ \\
          & $\Pr[\beff{>}1.9]$ & $.000$ & $.000$ & $.000$ & $.000$ \\
\bottomrule
\end{tabular}
\end{table}

\paragraph{Frequency of near-boundary writes.}
Every generator in the $S_5$ task is a transposition, and the model writes
near the boundary on almost every token. In a separate parity experiment, one
of $k$ equally frequent symbols toggles the bit. For $k=2,4,8$ and three
seeds per alphabet, the fraction of steps above $1.9$ tracks $1/k$, while
the fraction above $1$ stays near $.58$. In binary parity, initializing at
$\beta_0=1.9$ puts $99.2\%$ of writes above $1.9$ and halves the solved
length relative to $\beta_0=.1$, despite perfect training accuracy at both
initializations.

\subsection{Effective step sizes under coupled and decoupled decay}
\label{sec:exp:placement}

With the same gate range $\beta\le1$, we compare the three decay settings
in Remark~\ref{rem:placement} (Table~\ref{tab:e9}). Parity accuracy stays
near chance when we omit decay or apply it to the entire transition. With
decoupled decay, the model solves parity through length $256$ and approaches
chance by length $4096$. On $S_5$, it falls short even at the training length.
Reaching $\beff=1.98$ with $\beta\le1$ requires $\alpha\le.02$, which attenuates
the other directions needed for $S_5$ (Corollary~\ref{cor:tradeoff}).

\begin{table}[t]
\centering
\small
\caption{Effective step sizes and token accuracy for three decay settings with
$\beta\le1$. We train at length $128$ with three seeds.}
\label{tab:e9}
\begin{tabular}{@{}llccrr@{}}
\toprule
Task & Decay & $\beff$ p95 & $\Pr[\beff{>}1.9]$ & Acc. at $128$ & $L^\star$ \\
\midrule
parity & none       & $1.000$ & $.000$ & $.503$ & $0$ \\
parity & coupled    & $0.999$ & $.000$ & $.501$ & $0$ \\
parity & decoupled  & $1.980$ & $.493$ & $\mathbf{1.000}$ & $\mathbf{256}$ \\
\midrule
$S_5$  & none       & $1.000$ & $.000$ & $.234$ & $0$ \\
$S_5$  & coupled    & $0.999$ & $.000$ & $.229$ & $0$ \\
$S_5$  & decoupled  & $1.374$ & $.000$ & $.300$ & $0$ \\
\bottomrule
\end{tabular}
\end{table}

\paragraph{Input-dependent decay.}
We train on parity at length $64$ with six margins from $.005$ to $.30$
and three seeds per margin. Fixing $\alpha=\delta$ restricts the key-direction
eigenvalue to $[\delta-1,\delta]$, precluding an identity update on a nontoggle
symbol. Training accuracy ranges from $.561$ to $.660$. Allowing
$\alpha\in[\delta,1]$ preserves the effective step-size cap $2-\delta$ and
permits arbitrarily small updates on nontoggle symbols. Training accuracy
then reaches at least $.999$ at every margin, and the solved length plateaus
at $192$ for the four smallest margins.

\subsection{Transition order and gate range in modulo-five counting}
\label{sec:exp:order}

A modulo-five counter must advance through a cycle of order five. We test
Corollary~\ref{cor:order} by varying the number of rank-one writes per token
and the gate range (Figure~\ref{fig:synth}b and Table~\ref{tab:e7}). Only the
two-write model with the extended gate range achieves perfect accuracy on the
final training batch for all three seeds. On the same inputs, a counter that
stops at five reaches perfect training accuracy at every tested initialization,
with the $95$th percentile of $\beff$ between $.43$ and $.96$.

\begin{table}[t]
\centering
\small
\caption{Modulo-five training accuracy on the final batch (8192 tokens at step 4000)
and the $95$th percentile of $\beff$ in each run. We report the median and SD
across three seeds. Chance accuracy is $.20$.}
\label{tab:e7}
\begin{tabular}{@{}llrrrr@{}}
\toprule
 & & \multicolumn{2}{c}{Training accuracy} & \multicolumn{2}{c}{$\beff$ p95} \\
\cmidrule(lr){3-4}\cmidrule(l){5-6}
Writes per token & Gate & Median & SD & Median & SD \\
\midrule
$1$ & $(0,1)$ & $.224$ & $.005$ & $.915$ & $.056$ \\
$1$ & $(0,2)$ & $.234$ & $.013$ & $1.219$ & $.036$ \\
$2$ & $(0,1)$ & $.238$ & $.006$ & $.999$ & $<.001$ \\
$2$ & $(0,2)$ & $\mathbf{1.000}$ & $0$ & $1.996$ & $.002$ \\
\bottomrule
\end{tabular}
\end{table}

\subsection{Gate ranges and inference-time caps in research checkpoints}
\label{sec:exp:real}
\label{app:res:ckpt}
\label{sec:exp:clamp}

\begin{figure}[htbp]
\centering
\includegraphics{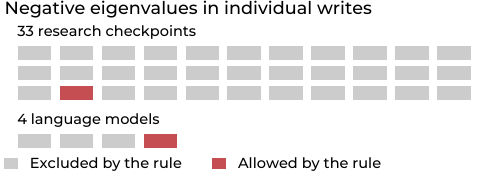}
\caption{Parameterizations that permit a negative eigenvalue in a single recurrent
update. Each square represents one of 33 research checkpoints or four open-weight
language models.}
\label{fig:ckpts}
\end{figure}

Of the 33 public linear-attention checkpoints in Figure~\ref{fig:ckpts}, only
\texttt{gated-deltaproduct-340M} uses the extended write gate. With coupled
decay, the gated delta rule has key-direction eigenvalue $\alpha(1-\beta)$
(Example~\ref{ex:gdn}). Enabling \texttt{allow\_neg\_eigval} in \texttt{fla}
changes the gate from $\beta=\sigma(W_\beta x)$ to $2\sigma(W_\beta x)$
\citep{yang2024fla}. With this gate, $\beta>1$ reverses the sign along the
key direction. Qwen3-Next uses the standard sigmoid gate
\citep{hf2026qwen3next}.

We compare this checkpoint with the standard-range
\texttt{gated-deltanet-340M} from the same author. They share width, depth,
and head dimensions but differ in initialization, training duration, and
Householder steps per token (two versus one). On 98k WikiText-103 tokens,
the $99$th percentile of $\beta$ exceeds one in 234 of 252 layer--head--step
combinations in the extended-range model and none of the 126 standard-range
combinations. In the extended-range model, $4.7\%$ of writes exceed $1.9$
in the final layer and fewer than $1\%$ do so in each other layer.

\paragraph{Within-checkpoint controls.}
We cap the extended-range gate at inference to isolate the effect of its range
(Appendix~\ref{app:exp:real}). A cap at one changes $47.2\%$ of gate values
on 618k WikiText-103 tokens. Overall NLL rises by $.083$ nats per token,
and NLL at closing double quotes falls by $.018$ nats. A cap of $1.9$
changes $0.4\%$ of gate values and has little effect on either loss. The
model scores at chance on synthetic in-context parity with and without the
cap at one.

We compare closing-quote NLL after inserting an unmatched quote before a word
or enclosing the same word in quotes. Across all three checkpoint settings,
the first original closing quote has higher mean NLL after the unmatched
insertion, even at distances of at least 49 words (Table~\ref{tab:r3d}).
Adding closed quotations progressively reduces the difference. Both trends
persist when we cap the extended-range gate at one.

\begin{table}[t]
\centering
\small
\caption{Closing-quote NLL (unmatched minus paired insertion, in nats) for the
$340$M models. The single-edit comparison uses 948 paragraphs, including 249
with at least 49 intervening words. The comparison with $m$ additional quotations
uses 528 paragraphs.}
\label{tab:r3d}
\begin{tabular}{@{}lrrrrrr@{}}
\toprule
 & \multicolumn{2}{c}{single edit} & \multicolumn{4}{c}{after $m$ closed quotations} \\
\cmidrule(lr){2-3}\cmidrule(l){4-7}
 & all & $\ge49$ words & $m{=}0$ & $1$ & $4$ & $12$ \\
\midrule
extended range          & $+.458$ & $+.332$ & $.384$ & $.221$ & $.116$ & $.040$ \\
extended range, cap $1$ & $+.463$ & $+.342$ & $.327$ & $.174$ & $.089$ & $.033$ \\
standard range          & $+.558$ & $+.485$ & $.429$ & $.219$ & $.105$ & $.030$ \\
\bottomrule
\end{tabular}
\end{table}

\subsection{Recurrent spectra and quote retention in language models}
\label{app:res:prod}

We evaluate the same paragraph pairs in the three hybrids and in RWKV-7.
We use the post-trained Qwen3.5-27B and the base Qwen3.5-9B and Kimi Linear
checkpoints (Appendix~\ref{app:exp:real}).

\paragraph{Recurrent operators.}
Qwen3.5 uses the coupled scalar decay in Example~\ref{ex:gdn}. Kimi Linear
applies positive diagonal decay $D$ before a gated write
$B=I-\beta\hat k\hat k^\top$ with $\beta\in(0,1)$ \citep{kimi2025linear}.
The product $BD$ is similar to $D^{1/2}BD^{1/2}$, a symmetric positive
semidefinite matrix with operator norm at most one. Its eigenvalues lie in
$[0,1]$. Both $B$ and $D$ are $1/2$-averaged in the Euclidean norm, so $BD$
is $2/3$-averaged in the same norm by \eqref{eq:additive}. Adding the write
value as a translation for each fixed input preserves averagedness. For
RWKV-7, the similarity transformation depends on the input. We derive the
following per-transition bound to set the eigenvalue floor.

\begin{proposition}[RWKV-7 transitions]
\label{prop:rwkv}
Let $A=\mathrm{Diag}(w)-(a\odot\kappa)\kappa^\top$ be the transition matrix
for one RWKV-7 head, with $w\in(\rho,1)^d$,
$\rho=e^{-e^{-1/2}}\approx0.545$, $a\in(0,1)^d$, and $\norm{\kappa}=1$.
Then $A$ is similar to the symmetric matrix $\mathrm{Diag}(w)-zz^\top$ with
$z=\sqrt a\odot\kappa$. All eigenvalues of $A$ are real and lie in $(\rho-1,1)$.
The smallest eigenvalue is negative if and only if
$\sum_i a_i\kappa_i^2/w_i>1$.
\end{proposition}

\begin{proof}
Set $\Lambda=\mathrm{Diag}(\sqrt a)$ and $z=\sqrt a\odot\kappa$. Then
$\Lambda^{-1}A\Lambda=\mathrm{Diag}(w)-zz^\top$ is symmetric. Since
$\norm{z}^2=\sum_i a_i\kappa_i^2<1$, its eigenvalues lie in
$[\min_iw_i-\norm{z}^2,\max_iw_i]\subset(\rho-1,1)$.
For $\lambda<\min_iw_i$, the matrix determinant lemma gives
\[
 \det(A-\lambda I)=\prod_i(w_i-\lambda)
 \left(1-\sum_i\frac{z_i^2}{w_i-\lambda}\right).
\]
The sum over $i$ increases strictly from zero as $\lambda$ increases
from $-\infty$. Since $\min_iw_i>0$, the determinant has a negative root
exactly when the sum at zero exceeds one. By eigenvalue interlacing, all
other eigenvalues are at least $\min_iw_i$.
\end{proof}

\begin{table}[ht]
\centering
\small
\caption{Spectral bounds and observed eigenvalues of the recurrent transitions.
Layer counts give recurrent and attention layers, respectively. The final two
columns give the fractions of transitions that meet each condition across
all recurrent layers and heads on $65$k WikiText-103 tokens.}
\label{tab:prod-gates}
\begin{tabular}{@{}lclcrrr@{}}
\toprule
 & Layers & Transition & Spectrum & Min. $\lambda$ & $\lambda_{\min}<0$ & $\beta>0.9$ \\
\midrule
Qwen3.5-9B-Base     & $24{+}8$  & $\alpha(I-\beta\hat k\hat k^\top)$ & $[0,1]$ & $0.000$ & $0$ & $.078$ \\
Qwen3.5-27B         & $48{+}16$ & $\alpha(I-\beta\hat k\hat k^\top)$ & $[0,1]$ & $0.000$ & $0$ & $.081$ \\
Kimi-Linear-48B-A3B & $20{+}7$  & $(I-\beta\hat k\hat k^\top)\mathrm{Diag}(\alpha)$ & $[0,1]$ & $0.000$ & $0$ & $.353$ \\
RWKV7-G1l-7.2B      & $32{+}0$  & $\mathrm{Diag}(w)-(a\odot\kappa)\kappa^\top$ & $(-.455,1)$ & $-.446$ & $.097$ & --- \\
\bottomrule
\end{tabular}
\end{table}

The observed spectra agree with Table~\ref{tab:prod-gates}. In RWKV-7, we
find negative eigenvalues in every layer. They occur less often at quote tokens
than elsewhere, but transitions with $\lambda_{\min}<-.3$ are about twice as
frequent there. We therefore compare clamping at quotes and elsewhere.

\begin{table}[ht]
\centering
\small
\caption{Closing-quote NLL (unmatched minus paired insertion, in nats) after
attention or recurrence cuts following the insertion, or after a spectral
intervention in RWKV-7. The final column gives the change in overall
language-model NLL in nats per token. The RWKV-7 controls modify transitions
with nonnegative spectra.}
\label{tab:app-prod-parity}
\begin{tabular}{@{}lrrrrrrr@{}}
\toprule
 & \multicolumn{2}{c}{single edit} & \multicolumn{4}{c}{after $m$ closed quotations} & \\
\cmidrule(lr){2-3}\cmidrule(l){4-7}
 & all & $\ge49$ w. & $m{=}0$ & $1$ & $4$ & $12$ & $\Delta$LM NLL \\
\midrule
Qwen3.5-9B               & $+.585$ & $+.354$ & $.088$ & $.028$ & $.015$ & $.028$ & --- \\
\quad attention cut      & $+.472$ & $+.320$ & $.018$ & $-.004$ & $.003$ & $.021$ & $+.59$ \\
\quad recurrence cut     & $+.047$ & $+.011$ & $.004$ & $.001$ & $.005$ & $.002$ & $+.12$ \\
Qwen3.5-27B              & $+.321$ & $+.225$ & $.100$ & $.092$ & $.074$ & $.028$ & --- \\
\quad attention cut      & $+.239$ & $+.155$ & $.040$ & $.038$ & $.036$ & $.014$ & $+.11$ \\
\quad recurrence cut     & $+.059$ & $+.025$ & $.029$ & $.022$ & $.016$ & $.008$ & $+.07$ \\
Kimi Linear              & $+.305$ & $+.156$ & $.075$ & $.094$ & $.075$ & $.049$ & --- \\
\quad attention cut      & $+.255$ & $+.102$ & $.047$ & $.073$ & $.066$ & $.043$ & $+.06$ \\
\quad recurrence cut     & $+.040$ & $+.029$ & $.022$ & $.013$ & $.011$ & $.007$ & $+.17$ \\
RWKV-7                   & $+.323$ & $+.181$ & $.073$ & $.100$ & $.061$ & $.013$ & --- \\
\quad clamp, all         & $+.263$ & $+.164$ & $.063$ & $.063$ & $.041$ & $.008$ & $+.0026$ \\
\quad clamp, at quotes   & $+.263$ & $+.167$ & $.063$ & $.063$ & $.040$ & $.007$ & --- \\
\quad clamp, elsewhere   & $+.320$ & $+.177$ & $.073$ & $.102$ & $.063$ & $.015$ & $+.0025$ \\
\quad control, anywhere  & $+.322$ & $+.185$ & $.074$ & $.102$ & $.063$ & $.013$ & --- \\
\quad control, at quotes & $+.324$ & $+.183$ & $.074$ & $.102$ & $.062$ & $.012$ & --- \\
\bottomrule
\end{tabular}
\end{table}

\begin{figure}[htbp]
\centering
\includegraphics[width=.57\linewidth]{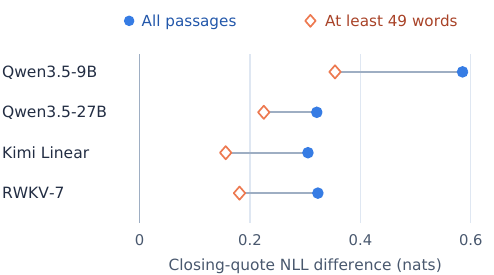}
\caption{Mean closing-quote NLL difference (unmatched minus paired insertion)
across all 948 paragraphs and across the 249 with at least 49 intervening words.}
\label{fig:quote-distance}
\end{figure}

\paragraph{Path and position controls.}
All four models assign higher mean NLL to the original closing quote after the
unmatched insertion, even with at least 49 intervening words
(Figure~\ref{fig:quote-distance}). In all three hybrids, cutting recurrence
removes most of the difference, and cutting both paths leaves at most $.001$
nats. Overall NLL responds differently. In Qwen3.5-9B, cutting attention
raises overall NLL more than cutting recurrence, yet preserves more of the
closing-quote effect (Table~\ref{tab:app-prod-parity}).

In Kimi Linear and RWKV-7, the edit effect increases after one intervening
closed quotation. After twelve, all four retain less of the original
difference. Kimi Linear retains the most at that point, and a recurrence
cut removes most of it.

In RWKV-7, clamping only at quote tokens and their immediate successors
changes $0.14\%$ of transitions and reproduces the reduction in the quote
effect under the global clamp. Clamping elsewhere accounts for nearly all
the increase in overall NLL and leaves the quote effect close to baseline.
Across four controls that modify nonnegative transitions and match the number,
location, or trace change of the clamps, the quote effect changes by at most
$.005$ nats (Appendix~\ref{app:exp:real}).

\subsection{Additional results on variable-length state tracking}
\label{app:res:ic}

Kimi Linear often favors one \textsc{dial} state, so raw accuracy oscillates
with the number of turns modulo three. We give each correct state equal weight
in Figure~\ref{fig:ic-run}b. In the two-lamp task, a blue flip preserves the
red-lamp state, and the mean effect of the earlier red edit stays positive
in all four models (Figure~\ref{fig:ic-edit} and Table~\ref{tab:ic-edit}).

\begin{table}[ht]
\centering\small
\caption{Edit effect in nats after one move on \textsc{lamp2} ($g=32$).
We report the mean $\pm$ sample SD across 64 matched items.}
\label{tab:ic-edit}
\begin{tabular}{@{}lrrr@{}}
\toprule
Model & Toggle & Identity & Identity minus toggle \\
\midrule
Qwen3.5-9B  & $-.061\pm.116$ & $+.235\pm.260$ & $+.296\pm.332$ \\
Qwen3.5-27B & $+.025\pm.181$ & $+.503\pm.467$ & $+.478\pm.499$ \\
Kimi Linear & $-.020\pm.117$ & $+.151\pm.198$ & $+.171\pm.258$ \\
RWKV-7      & $-.069\pm.076$ & $+.144\pm.107$ & $+.213\pm.173$ \\
\bottomrule
\end{tabular}
\end{table}

\begin{table}[ht]
\centering\small
\caption{Edit effects and within-item differences in nats for Qwen3.5-27B after
one move on \textsc{lamp} (mean $\pm$ sample SD across 64 matched items per gap).}
\label{tab:attn-paired}
\begin{tabular}{@{}llrrr@{}}
\toprule
Gap $g$ & Move or contrast & Full & Restricted & Full minus restricted \\
\midrule
32  & Identity          & $+1.82\pm.87$ & $+1.42\pm.75$ & $+.41\pm.59$ \\
32  & Flip              & $+.49\pm.50$ & $-.12\pm.28$  & $+.62\pm.49$ \\
32  & Flip minus identity & --- & --- & $+.21\pm.62$ \\
160 & Identity          & $+.85\pm.53$ & $+.47\pm.28$ & $+.38\pm.38$ \\
160 & Flip              & $-.04\pm.23$ & $-.17\pm.16$ & $+.13\pm.23$ \\
160 & Flip minus identity & --- & --- & $-.25\pm.43$ \\
\bottomrule
\end{tabular}
\end{table}

For RWKV-7, Table~\ref{tab:rwkv-paired} reports paired changes in nats.
Figure~\ref{fig:mech}b reports mean single-edit log odds as a fraction of the
unclamped mean.

\begin{table}[htbp]
\centering\small
\caption{RWKV-7 edit effect on \textsc{lamp} with no subsequent move ($k=0$).
For each eigenvalue floor, we report the within-item change in nats from
the unclamped model (mean $\pm$ sample SD across 64 items per gap).}
\label{tab:rwkv-paired}
\begin{tabular}{@{}lrrrrr@{}}
\toprule
Gap $g$ & Unclamped mean $E$ & Floor $-.3$ & Floor $-.2$ & Floor $-.1$ & Floor $0$ \\
\midrule
8   & $+.246$ & $-.006\pm.015$ & $-.017\pm.035$ & $-.031\pm.061$ & $-.059\pm.095$ \\
16  & $+.304$ & $-.006\pm.012$ & $-.017\pm.027$ & $-.033\pm.049$ & $-.066\pm.089$ \\
64  & $+.144$ & $-.006\pm.008$ & $-.012\pm.017$ & $-.021\pm.027$ & $-.036\pm.040$ \\
128 & $+.085$ & $-.004\pm.006$ & $-.009\pm.013$ & $-.014\pm.020$ & $-.022\pm.031$ \\
\bottomrule
\end{tabular}
\end{table}

On the single-lamp task, Qwen3.5-27B retains a positive edit effect through
four consecutive flips at $g=0$. At $g=32$, restricting attention to the
prompt prefix and current token reduces the effect more after a flip than
after an identity move (Table~\ref{tab:attn-paired}). At $g=128$, the
restricted model retains a positive effect after a wait and a negative
effect after a flip. At $g=160$, the effect after a flip is near zero even
with full attention. Restricting attention reduces the effect more after an
identity at this gap, although it remains positive (Figure~\ref{fig:ic-window}).
This gap exceeds the maximum lookback of 144 tokens through the 48 stacked
width-four convolutions, leaving the recurrent fast weights as the path
from the edit to the readout under restricted attention.

\section{Future Work}
\label{sec:future-work}

One direction is to bound write and readout errors in deployed recurrent kernels. The
threshold in Appendix~\ref{app:round} would then identify the output gaps
at which repeated writes on a fixed input permit only finitely many consecutive
switches. For hybrids, we could characterize when a growing attention cache
has a finite summary that preserves future predictions. For approximate
layerwise summaries, the counterexample in Appendix~\ref{app:hybrid} motivates
testing whether later layers can distinguish histories with the same label by
amplifying a small residual.

We could extend state tracking beyond 64 moves by varying the number of
toggles at fixed delay and total move count, then varying delay at fixed
toggle count. Applying the attention restriction in Figure~\ref{fig:ic-window}
to both comparisons would identify when the model can still use an earlier
edit to update its answer and when it retains the edit only through identity
moves.

\end{document}